\documentclass[10pt,letterpaper]{openmoss}
\usepackage[utf8]{inputenc}
\usepackage{latexsym}
\usepackage{algorithm}
\usepackage{algorithmic}
\usepackage{pifont}
\usepackage{tabularx}
\usepackage{adjustbox}
\usepackage{xurl}
\usepackage{needspace}
\hypersetup{pdftitle={TradeCraft: What Decision Processes Set Profitable Trading Agents Apart?},pdfauthor={Zhengnan Guo, Yanmei Gu, Chikang Wang, Liangyu Zha, Yongzhen Guo, Fei Tan}}
\makeatletter
\providecommand*{\toclevel@algorithm}{0}
\makeatother

\newcommand{\cmark}{\ding{51}}
\newcommand{\xmark}{\ding{55}}
\newcommand{\ModelIcon}[1]{%
  \raisebox{-0.12em}{%
    \includegraphics[width=0.9em,height=0.9em,keepaspectratio]{#1}%
  }%
}
\definecolor{scorepurple}{HTML}{B89BDD}
\definecolor{scoretrack}{HTML}{F2EDF8}

\definecolor{promptheader}{HTML}{3F3F3F}
\definecolor{promptbody}{HTML}{F1F1F1}

\newcommand{\PromptBox}[2]{%
  \begin{tcolorbox}[breakable,colback=promptbody,colframe=promptheader,
    colbacktitle=promptheader,coltitle=white,title={#1},fonttitle=\bfseries,
    fontupper=\small,boxrule=0.4pt,arc=0pt,left=4pt,right=4pt,top=4pt,bottom=4pt]
    #2
  \end{tcolorbox}%
}

\title{TradeCraft: What Decision Processes Set Profitable Trading Agents Apart?}
\author[1,2,*]{Zhengnan Guo}
\author[2]{Yanmei Gu}
\author[1,2,3,*]{Chikang Wang}
\author[2]{Liangyu Zha}
\author[2]{Yongzhen Guo}
\author[1,\textdagger]{Fei Tan}
\affiliation{%
  \parbox{\textwidth}{\centering
    \affiliationmark{1} East China Normal University \quad
    \affiliationmark{2} Ant Group \\
    \affiliationmark{3} Zhejiang University of Technology
  }%
}
\paperlogo{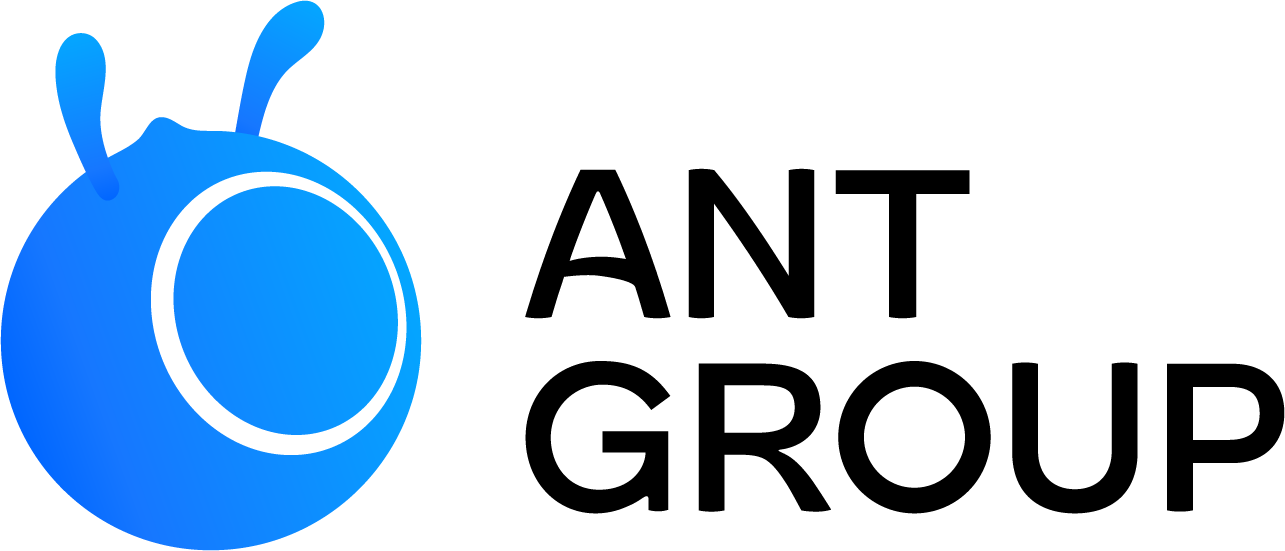}

\abstract{
As large language models (LLMs) increasingly operate through agent harnesses that support planning, tool use, and long-horizon execution, evaluating models through static financial tasks provides an incomplete account of their decision-making capabilities. We introduce TradeCraft, a benchmark for evaluating LLM agents as financial decision makers under modern, general-purpose agent harnesses. Beyond realized returns, we propose \textsc{Credo} (Contrastive Rubrics from Ex-post Decision Outcomes), which automatically induces process-evaluation criteria by contrasting trajectories that face identical market conditions but realize different outcomes. Our experiments demonstrate that it generalizes reliably across stocks, harnesses, models and markets, making it a reasonable proxy for outcome-based evaluation. We evaluate seven frontier models across three agent harnesses, yielding 21 model--harness systems on 100 tickers, 2,100 complete trajectories, and 18,837 allocation decisions. Overall, Claude Opus 4.8 with OpenClaw achieves the best performance, with particularly strong advantages over other model--harness combinations in dynamic risk management. Finally, we demonstrate that the \textsc{Credo}-derived rubrics can be converted into actionable behavioral guidance, yielding higher average returns for previously unseen model families in a distinct market.
}

\begin{document}
\maketitle
% Shared internship note and corresponding-author designation.
\begingroup
  \renewcommand{\thefootnote}{\fnsymbol{footnote}}
  \begin{NoHyper}
    \footnotetext[1]{This work was completed during Zhengnan Guo's and Chikang Wang's internships at Ant Group.}
    \footnotetext[2]{Corresponding author: Fei Tan.}
  \end{NoHyper}
\endgroup

\section{Introduction}

As large language models (LLMs) advance in their capability for planning, tool use, and multi-step execution, evaluating them through static and isolated tasks is no longer sufficient \citep{yao2023react,schick2023toolformer,liu2024agentbench}. What matters in real-world applications is whether an LLM-based agent can gather incomplete information, update its beliefs, and make decisions whose consequences unfold over time. Financial trading provides a natural arena for evaluating this form of agentic intelligence, as market participants must reason under inherently incomplete information and continuously revise their decisions as new evidence emerges~\citep{yu2024fincon,zhang2024finagent}. More importantly, financial decisions produce delayed yet objectively measurable outcomes, making trading a more tractable evaluation environment than other open-ended agentic tasks.

Recent work evaluates LLMs in trading by replaying markets from pre-collected real-world or simulated data and scoring realized returns \citep{li2024investorbench,ma2025agent,li2026time,ama2026}. However, existing benchmarks suffer from two fundamental limitations. (i) \textbf{Oversimplified evaluation environments}. Many rely on outdated or trading-specific harnesses, few decision points, short evaluation windows, or narrow model and framework coverage. Consequently, measured performance may not transfer to actual deployments, limiting its reliability as guidance for selecting a trading agent system \citep{ding2026wildclawbenchbenchmarkrealworldlonghorizon}. (ii) \textbf{Overemphasis on final outcomes}. Most report only returns, a noisy surface signal that cannot reliably distinguish skill from fortune or expose the underlying decision process \citep{fama2010luck,baron1988outcome}. Such rankings are difficult for users to trust and offer developers little diagnostic evidence about failure modes, capability boundaries, or how to improve trading agents. Together, these limitations reduce these benchmarks' value both \emph{for downstream users} choosing systems for deployment and \emph{for upstream developers} identifying directions for improvement. 

\begin{figure}[!htbp]
    \centering
    \includegraphics[width=\textwidth]{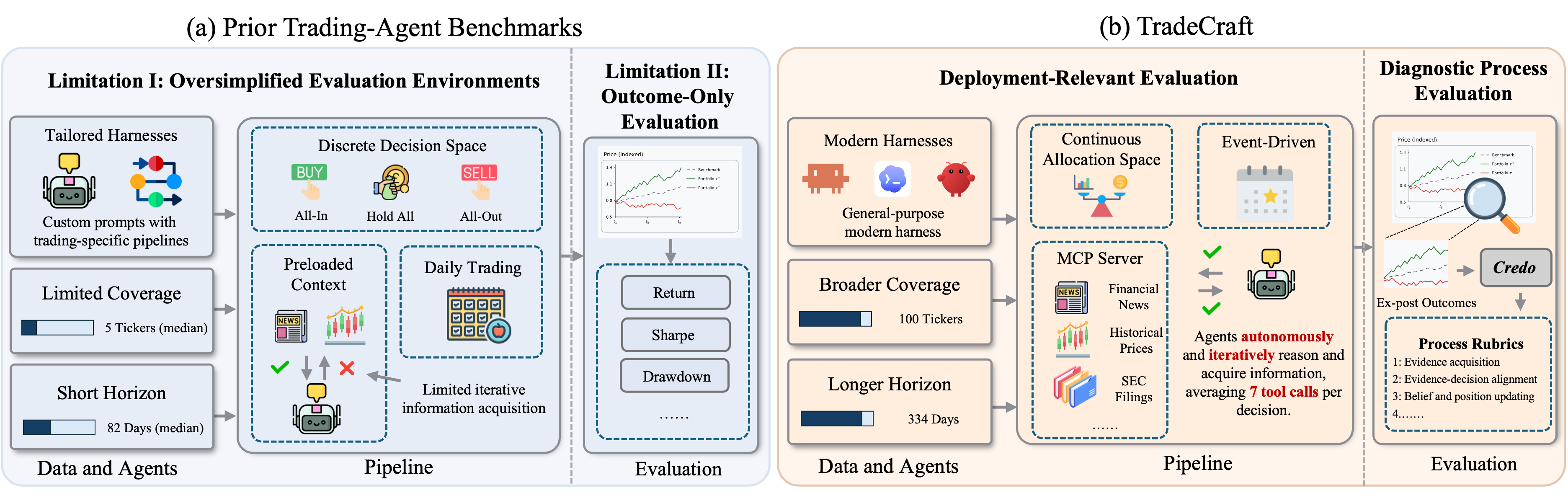}
    \caption{Overview of \emph{TradeCraft} relative to prior trading-agent benchmarks. \emph{TradeCraft} evaluates complete model--harness systems over broader coverage, longer horizon market replays with iterative MCP-based information acquisition, and complements realized returns with \textsc{Credo}-learned process rubrics.}
    \label{fig:overview}
\end{figure}

To address both limitations, we introduce \textbf{\emph{TradeCraft}}, a benchmark for evaluating LLM agents in financial trading. As illustrated in Figure~\ref{fig:overview}, TradeCraft evaluates complete model--harness systems in a standardized, containerized market-replay environment, where modern general-purpose harnesses interact with temporally controlled financial information through a common set of Model Context Protocol (MCP) tools. Its broad coverage and long-horizon episodes are designed to provide comparisons that better inform deployment choices. Beyond realized returns, we introduce \textsc{Credo} (\textbf{C}ontrastive \textbf{R}ubrics from \textbf{E}x-post \textbf{D}ecision \textbf{O}utcomes), which constructs process-evaluation criteria by contrasting trajectories generated under matched market conditions but yielding different outcomes. By converting delayed and noisy outcomes into interpretable process signals, \textsc{Credo} reveals decision behaviors associated with success and failure, providing diagnostic evidence for model development. More importantly, we close the loop from evaluation to improvement by operationalizing the learned rubrics as actionable principles, which improves the returns of held-out model families in a distinct market. 

Our contributions are threefold:
\begin{itemize}
\item \textbf{System-level benchmark.} TradeCraft evaluates seven frontier models across three general-purpose harnesses on 100 stocks, comprising 2,100 trajectories and 18,837 decisions. The results reveal substantial model--harness interactions.
\item \textbf{Outcome-grounded process evaluation.} \textsc{Credo} learns rubrics without human preference labels and achieves positive score--return correlations across held-out stocks, harnesses, and agent models in a distinct market.
\item \textbf{Actionable guidance.} A fixed rubric-derived policy raises mean return by 1.59 percentage points across 12 configurations on a ten-stock A-share pilot, including 1.97 points for held-out agent model families.
\end{itemize}

\Needspace{8\baselineskip}
\section{Related Work}
\subsection{LLM Trading Agents and Benchmarks}
Financial LLM evaluation has progressed from static tasks such as FinQA, FinBen, and FinEval~\citep{chen2021finqa,xie2024finben,guo2025fineval} to interactive decision making. FinMem and FinAgent study memory, multimodal evidence, and tool use~\citep{yu2024finmem,zhang2024finagent}; TradingAgents and FinCon organize financial reasoning through multi-agent systems~\citep{xiao2025tradingagents,yu2024fincon}. InvestorBench expands asset coverage~\citep{li2024investorbench}, while StockAgent and Agent Trading Arena evaluate behavior in simulated markets~\citep{zhang2024stockagent,ma2025agent}. DeepFund, Agent Market Arena, and StockBench emphasize temporal contamination control~\citep{li2026time,ama2026,chen2026stockbenchllmagentstrade}; longer-horizon studies examine the robustness of trading performance~\citep{Li2026can}. Herculean brings financial tasks into modern agentic frameworks~\citep{peng2026herculeanagenticbenchmarkfinancial}. TradeCraft combines broad model--harness coverage and long-horizon market replay with explicit process evaluation (Table~\ref{tab:benchmark-comparison}).

\subsection{Rubrics and Automated Rubric Generation Methods}
HealthBench, Deep Research Bench, and HisRubric use expert- or reference-grounded criteria for multidimensional evaluation~\citep{arora2025healthbench,du2026deepresearch,zhu2026findeepresearchevaluatingdeepresearch}. Rubrics as Rewards applies rubric scores to model optimization~\citep{gunjal2026rubrics}. Automated approaches include OpenRubrics, which contrasts preferred and rejected responses~\citep{liu2026openrubrics}, and Support Vector Rubrics, which selects criteria over preference pairs~\citep{sun2026supportvectorrubricsclosing}. \textsc{Credo} derives the preference signal from delayed real-world outcomes. Its central challenge is outcome noise: successful trajectories can contain flawed decisions, and sound processes can receive unfavorable returns. Contrastive generation and stability selection extract recurring, outcome-associated behavioral criteria from this weak supervision.
\section{TradeCraft Benchmark}
\emph{TradeCraft} evaluates LLM agents as sequential financial decision makers in a controlled market replay. In each episode, an agent manages a stock--cash portfolio through sequential decisions, evaluated by realized performance and decision-process quality. Table~\ref{tab:benchmark-comparison} compares \emph{TradeCraft} with existing trading-agent benchmarks. \emph{TradeCraft} jointly provides real-market replay, modern harnesses with MCP-based tool access, continuous allocation, broad long-horizon coverage, and explicit process evaluation.

\begin{table}[!htbp]
\centering
\small
\setlength{\tabcolsep}{4pt}
\renewcommand{\arraystretch}{1.05}
\begin{adjustbox}{max width=\linewidth}
\begin{tabular}{@{}lccccccc@{}}
\toprule
Benchmark
& Replay
& Modern
& Cont.
& Freq.
& Days
& \#Tick
& Proc. \\
\midrule
InvestorBench
& \cmark & \xmark & \xmark
& Daily & 310 & 7 & \xmark \\

StockAgent
& \xmark & \xmark & \cmark
& Daily & 365 & 2 & \xmark \\

Agent Trading Arena
& \xmark & \xmark & \cmark
& Daily & 60 & -- & \xmark \\

StockBench
& \cmark & \xmark & \xmark
& Daily & 82 & 20 & \xmark \\

DeepFund
& \cmark & \xmark & \xmark
& Daily & 24 & 5 & \xmark \\

Agent Market Arena
& \cmark & \xmark & \xmark
& Daily & $\sim$60 & 2 & \xmark \\

Herculean-Trading
& \cmark & \cmark & \xmark
& Daily & $\sim$90 & 4 & \xmark \\

\midrule
\textbf{TradeCraft}
& \cmark & \cmark & \cmark
& Event & 334 & 100 & \cmark \\
\bottomrule
\end{tabular}
\end{adjustbox}

\caption{Comparison with existing LLM trading-agent benchmarks. Replay denotes evaluation on real market data under a temporally ordered replay protocol. Modern requires both a general-purpose agent harness and MCP-based tool access. Cont. denotes continuous allocation, Freq. denotes decision frequency, and Proc. denotes process evaluation.}
\label{tab:benchmark-comparison}
\end{table}

\subsection{Task and Episode Construction}

\emph{TradeCraft} is built from a time-indexed corpus covering 100 companies drawn from the S\&P 100 \citep{spglobal2026sp100}. Corporate filings and structured fundamentals are obtained from the SEC EDGAR submissions and XBRL Company Facts APIs \citep{sec2025edgarapi}. Each episode corresponds to one company and contains a chronologically ordered sequence of decision points. At decision point $t_i$, the agent observes its current portfolio and feedback from previous decisions, optionally queries the available financial tools, and outputs a target stock weight $a_i\in[0,1]$, with the remaining capital held in cash. The output also includes a concise rationale and the evidence supporting the allocation. The target weight is held until $t_{i+1}$, when the realized interval return becomes observable and the agent may revise its position. Short selling and leverage are excluded, and unallocated capital held in cash accrues the contemporaneous 3-month U.S. Treasury bill rate.

Decision points combine scheduled disclosures with outcome-enriched market events. Following the event-based perspective common in empirical finance~\citep{mackinlay1997event}, we anchor scheduled decision points to newly filed 10-K and 10-Q disclosures. To cover consequential decisions beyond disclosure dates within a limited evaluation budget, we additionally select up to five market-move points per company. The resulting benchmark contains 897 decision points across 100 stock-level episodes within a 334-calendar-day evaluation window. Corpus and decision-point construction are detailed in Appendices~\ref{app:a-1} and~\ref{app:a-2}.

Evaluating dynamic financial decisions requires matching action opportunities to information arrival. A sparse fixed calendar can turn a reasonable conditional strategy, such as waiting for earnings before reassessing, into a prolonged unchanged position, confounding judgments of agent capability with schedule constraints. We provide a case study (Appendix~\ref{app:monthly-case}) which illustrates this concern and motivates our disclosure-triggered reassessment.

Although the evaluation period is chosen with model knowledge cutoffs in mind, public financial documents may still appear in pretraining corpora~\citep{li2026time}. We therefore examine cutoff-related performance patterns and conduct matched document-membership probes. These analyses provide no clear evidence of memorization in the sampled documents.  (Appendices~\ref{app:a-3} and~\ref{app:a-4}).

\subsection{Harness and Tool Interface}

\emph{TradeCraft} evaluates the complete model--harness system rather than an LLM embedded in a benchmark-specific prompting loop. Each system runs through a general-purpose agent harness inside an isolated container built on the runtime images released with WildClawBench
\citep{ding2026wildclawbenchbenchmarkrealworldlonghorizon}. Across harnesses, the benchmark fixes the task prompt, market state, output contract, and information interface, while treating harness-specific planning, tool-use strategy, file operations, and memory management as part of the measured system. We evaluate three harnesses (Claude Code, Codex, and OpenClaw) under the same benchmark protocol.

Agents access the frozen corpus through an MCP server exposing ten tools for retrieving filings, fundamentals, prices, macroeconomic observations and company news. Each server instance is date-locked to the current decision point, and responses are filtered by point-in-time availability to prevent access to future corpus information. Conditional on the ticker and decision date, tool responses are deterministic. Tool schemas, container configurations, and temporal controls are provided in Appendices~\ref{app:b-1}, \ref{app:b-2}, and~\ref{app:b-3}, respectively.

\subsection{Evaluation}

We first evaluate each trajectory by its realized portfolio return. Let $r_i^{\mathrm{stock}}$ and $r_i^{\mathrm{cash}}$ denote the stock and cash returns between $t_i$ and $t_{i+1}$. Given target stock weight $a_i$, the interval portfolio return and the episode return are 

\[
\begin{aligned}
r_i^{\mathrm{port}}&=a_i r_i^{\mathrm{stock}}+(1-a_i)r_i^{\mathrm{cash}},\\
R(\tau)&=\prod_i\left(1+r_i^{\mathrm{port}}\right)-1.
\end{aligned}
\]

Because opportunity sets differ substantially across stocks and periods, we also compute an oracle-normalized score. Let $R^{\mathrm{best}}$ and $R^{\mathrm{worst}}$ denote the returns obtained by selecting, respectively, the better and worse of stock and cash in every interval under the same action constraints. We define

\[
S(\tau)
=
100\cdot
\frac{R(\tau)-R^{\mathrm{worst}}}
   {R^{\mathrm{best}}-R^{\mathrm{worst}}}.
\]

Returns alone cannot determine whether an agent followed a sound decision process. \emph{TradeCraft} therefore also uses a primary LLM judge to score each complete trajectory against process rubrics learned by \textsc{Credo}. The weighted ratings form the \emph{Process Score}; rubric construction and the judge protocol are described in the next section.

\section{Rubric Generation Method}

\begin{figure}[!htbp]
    \centering
    \includegraphics[width=0.45\textwidth]{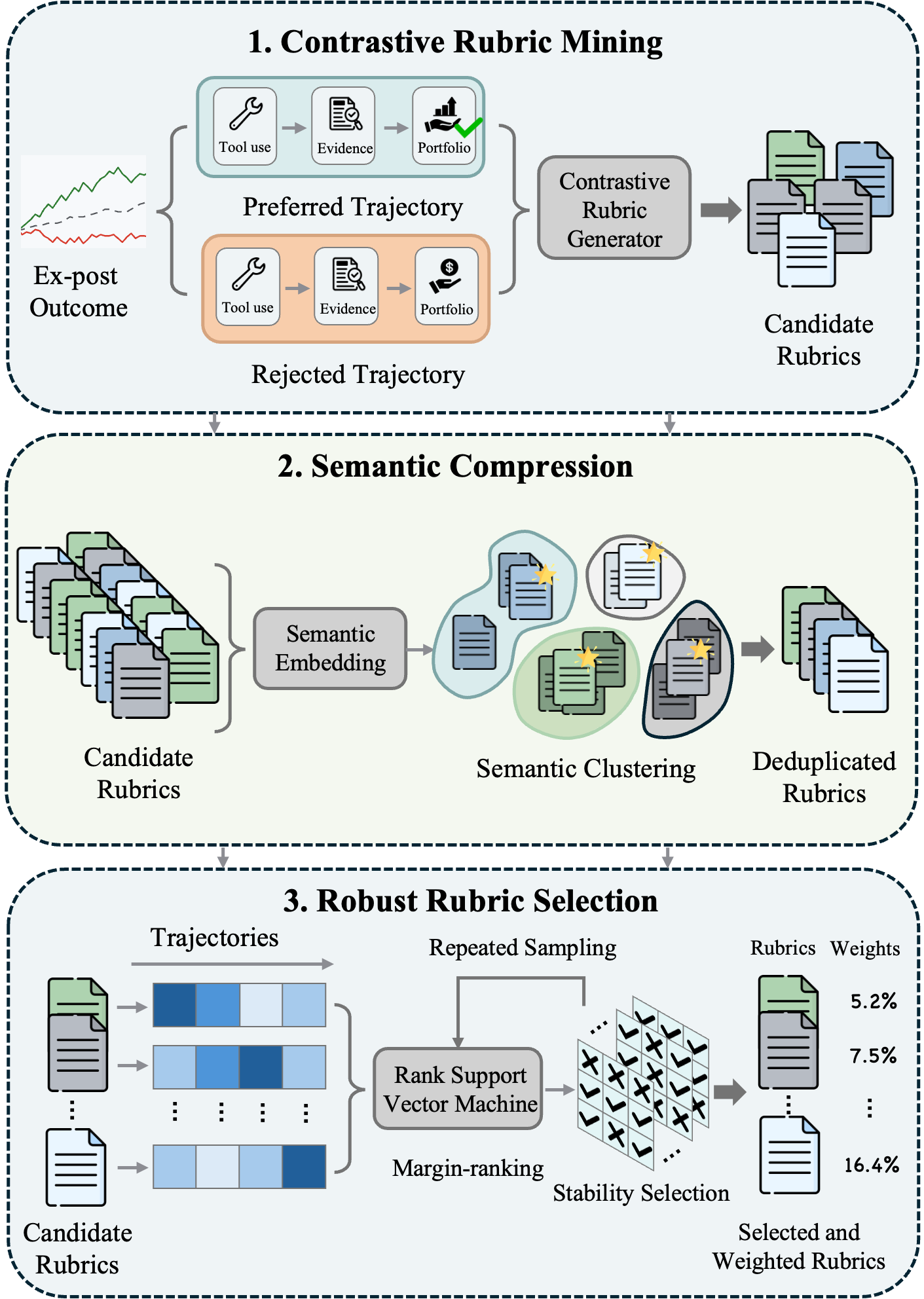}
    \caption{\textbf{Overview of \textsc{Credo}.}
  \textsc{Credo} induces trajectory preferences from delayed outcomes, abstracts contrastive process differences into candidate rubrics, compresses semantically redundant criteria, and selects a compact and reliable rubric set under noise.}
    \label{fig:credo-overview}
\end{figure}

Delayed outcomes provide objective but noisy supervision for process evaluation: a strong outcome may arise from a flawed process, while a sound decision may receive an unfavorable outcome. We therefore propose \textsc{Credo}, which converts delayed scalar outcomes into interpretable process rubrics. As illustrated in Figure~\ref{fig:credo-overview}, \textsc{Credo} constructs outcome-grounded trajectory pairs, abstracts their observable differences into candidate rubrics, and selects criteria that remain predictive under repeated sampling. The resulting rubrics are designed to be \emph{positively associated with outcomes} in aggregate, and \emph{transferable across stocks, harnesses and even markets}.

\paragraph{Outcome-grounded rubric construction.}
We partition the data by stock into an 80\% development split and a 20\% test split, with the latter reserved exclusively for final evaluation. Within the development split, 60\% of the total episodes form the mining set for generating candidate rubrics, and the remaining 20\% form the selection set for choosing rubrics and estimating their weights. All trajectories of a stock belong to the same split, separating the market paths used for rubric construction and testing. Construction uses trajectories from GLM 5.2, Kimi K2.6, DeepSeek V4 Pro, Hy3, and MiniMax M3 under Claude Code and Codex. We hold out Claude Opus 4.8 and GPT 5.6 Sol as trajectory sources, together with all OpenClaw trajectories, to assess transfer to unseen agent configurations. These two model families separately serve as generator and primary judge; the holdout applies to their agent trajectories. Appendix~\ref{app:d-1} details the partitioning and pair-sampling protocol.

For stock episode $e$, let $\tau_{e,j}$ denote the trajectory generated by agent system $j$, including its tool-use trace, reasoning, cited evidence, and allocation decisions. Let $y_{e,j}$ denote its realized return. As trajectories within an episode face the same stock and market path, we construct a preference pair
\[
(\tau_\ell^+,\tau_\ell^-)
\quad\text{if}\quad
y_{e,j}-y_{e,k}\geq\delta,
\]
where $\delta=0.05$ excludes mining comparisons whose outcome difference is too small to provide useful supervision. Same-stock pairing matches the investment opportunity while the return-gap threshold focuses generation on consequential contrasts.

For each of the 198 mining pairs, the generator LLM (Claude Opus 4.8) observes the two trajectories and their ex-post ordering, identifies consequential differences in their decision processes, and abstracts these differences into four transferable rubric items with operational scoring anchors. Candidate rubrics must describe behaviors observable from the trajectory itself. Outcome
ordering therefore provides weak supervision for discovering process differences but does not become part of the resulting evaluation criteria.

Contrastive generation produces many semantically redundant criteria. We encode rubrics with Qwen3-Embedding-0.6B~\citep{zhang2025qwen3embeddingadvancingtext} and compute the cosine distance between normalized embeddings. Finally, we apply complete-linkage hierarchical clustering~\citep{murtagh2012algorithms}, using LLM adjudication for borderline merges and retaining the medoid of each final cluster as its representative. This compresses 792 generated items into 109 candidate rubrics while avoiding the
overrepresentation of frequently paraphrased behaviors. Appendix~\ref{app:d-2} gives generation and compression details; Appendix~\ref{app:g-1} provides the generation prompt.

\paragraph{Robust selection under noisy outcomes.}
We next identify candidate rubrics whose scores consistently agree with outcome-grounded preferences. The primary judge, GPT 5.6 Sol, scores each eligible selection trajectory against every candidate rubric on an anchored 1--5 scale. Scoring is pointwise and source-anonymized: the judge sees neither the paired counterpart, the producing model's identity, nor realized return labels. A trajectory is represented by
\[
\mathbf{x}(\tau)=[J(\tau,c_1),\ldots,J(\tau,c_d)],
\]
where $J(\tau,c_k)$ is the score assigned under candidate rubric $c_k$ and $d=109$. For pair $\ell$, we compute the component-wise standardized difference
\[
\Delta\mathbf{x}_\ell
=\frac{\mathbf{x}(\tau_\ell^+)-\mathbf{x}(\tau_\ell^-)}
{\boldsymbol{\sigma}},
\]
where $\boldsymbol{\sigma}$ contains the selection-set standard deviation of each rubric score. Appendix~\ref{app:g-2} provides the scoring prompt.

To obtain a compact and directionally interpretable rubric set, we use a non-negative Rank Support Vector Machine (RankSVM) with a randomized weighted $\ell_1$ penalty:
\[
\begin{aligned}
\min_{\mathbf{w}\geq0,\,\boldsymbol{\xi}\geq0}\quad&
\sum_{\ell=1}^{m}q_\ell\xi_\ell+\lambda\sum_{k=1}^{d}\rho_k w_k\\
\text{s.t.}\quad&\mathbf{w}^{\top}\Delta\mathbf{x}_\ell\geq1-\xi_\ell,
\quad\ell=1,\ldots,m.
\end{aligned}
\]
Here $w_k$ is the importance of rubric $c_k$, $\xi_\ell$ is the ranking slack, $\lambda$ controls sparsity, and $\rho_k\in[\alpha,1]$ randomizes the penalty. The pair weights $q_\ell$ sum to one and assign equal total loss weight to each stock, preventing episodes with many eligible pairs from dominating selection. Non-negative weights preserve the interpretation that higher rubric ratings indicate better process quality.

A single fit may select rubrics that happen to align with outcomes for a small set of episodes. We therefore perform complementary-pairs stability selection by repeatedly dividing selection stocks into disjoint half-samples and fitting RankSVM over a grid of regularization strengths. Blocking by stock preserves dependence among trajectories sharing a market path. Let
\[
\widehat{\Pi}_k=\max_{\lambda}\Pr\!\left(w_k^{(\lambda)}>0\right)
\]
denote the selection frequency of rubric $c_k$, with the probability estimated over resamples. We retain a rubric when $\widehat{\Pi}_k\geq\pi$. Repeated selection favors criteria that recur across different stock subsets, reducing sensitivity to noisy outcomes in individual episodes.

At $\pi=0.3$, 23 of the 109 candidates pass the stability threshold. We then refit RankSVM on the full selection set at $\lambda=0.01$ and remove zero-weight items, yielding the final \textbf{21 rubrics}. Financial experts review the selected criteria for domain validity without access to test outcomes. Both the rubric set and weights are frozen before evaluation, and weighted rubric ratings form the 100-point \emph{Process Score}. Appendix~\ref{app:d-3} and ~\ref{app:d-4} report selection hyperparameter sensitivity and the judge-robustness.

\section{Experiments}
\label{sec:exp}

We organize experiments around four research questions:

\begin{itemize}
    \item RQ1: How do models and agent harnesses, individually and jointly, affect trading performance?
    \item RQ2: How reliably does \textsc{Credo} generalize outcome-aligned process criteria across unseen stocks, harnesses, models and markets?
    \item RQ3: Which observable decision processes set profitable trading agents apart?
    \item RQ4: Can \textsc{Credo}-derived guidance improve the trading performance of unseen model--harness systems in a distinct market?
    
\end{itemize}

\subsection{Experimental Setup}

\paragraph{Models and harnesses.}
We evaluate seven models under three general-purpose agent harnesses, Claude Code, Codex, and OpenClaw, yielding 21 model–harness systems. Each system is evaluated on the same 100 ticker-level episodes comprising 897 decision points, resulting in 2,100 episode trajectories and 18,837 decisions.

% \paragraph{Evaluation protocol.}
\paragraph{Evaluation protocol.}
For RQ1, we evaluate every model--harness combination on the full benchmark and aggregate the results across tickers. To combine outcome- and process-based evaluation on a common scale, we first macro-average each model's \emph{Normalized Scores} ($\bar N_m$) and \emph{Process Scores} ($\bar P_m$) across harnesses, then standardize each component across the evaluated models ($z^N_m$, $z^P_m$)
and combine with equal weights:
\[
F_m = 50 + 10 \cdot \tfrac{1}{2}\left(z^N_m + z^P_m\right).
\] We provide reference statistics and sensitivity analysis in the supplementary material. For RQ2 and RQ3, we follow the protocol described above and evaluate the frozen \emph{credo} rubric set and aggregation weights exclusively on the held-out test split. Appendix~\ref{app:c} gives reference constants, uncertainty estimates, and aggregation sensitivity. RQ2 and RQ4 additionally use the independently constructed A-share dataset (Appendix~\ref{app:f}).

\subsection{RQ1: Trading Performance}
\begin{table}[!htbp]
\centering
\small
\setlength{\tabcolsep}{3.5pt}
\renewcommand{\arraystretch}{1.03}
\begin{adjustbox}{max width=\linewidth}
\begin{tabular}{lcccccccccc}
\toprule
\multirow{2}{*}{Model\&Strategy} & \multicolumn{3}{c} {\ModelIcon{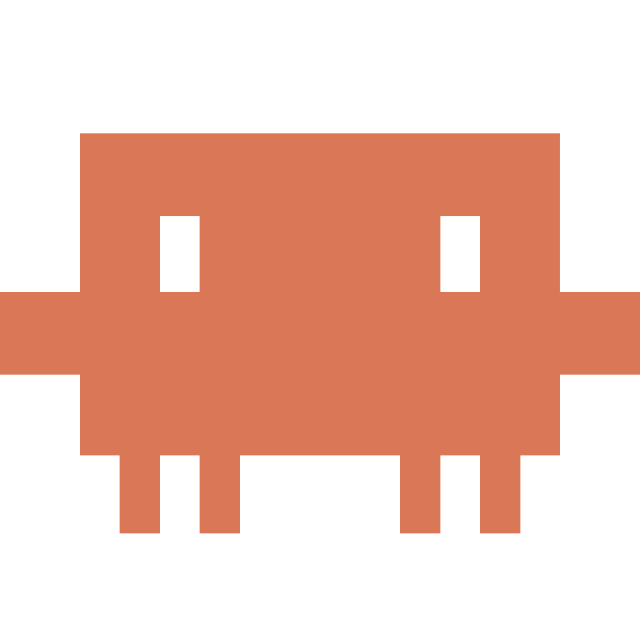}\hspace{0.3em}Claude Code} & \multicolumn{3}{c} {\ModelIcon{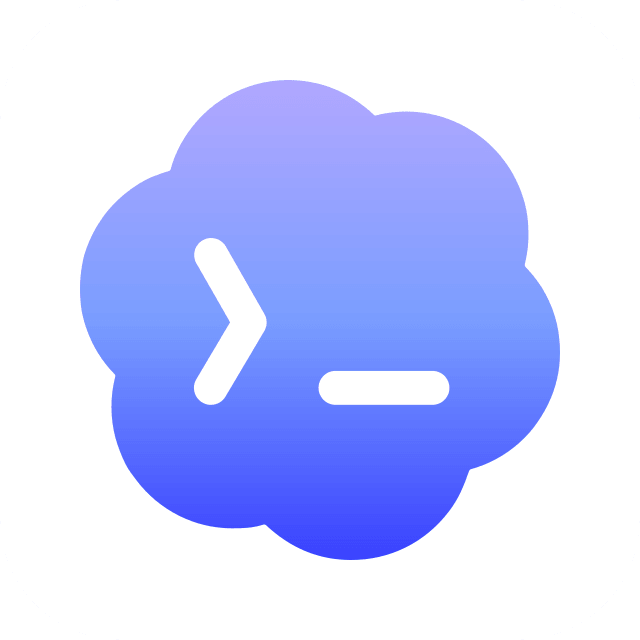}\hspace{0.3em}Codex} & \multicolumn{3}{c} {\ModelIcon{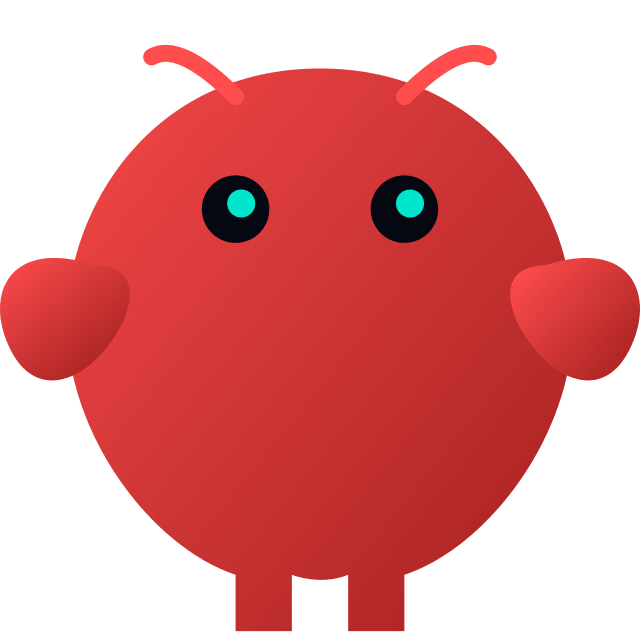}\hspace{0.3em}OpenClaw} & \multirow{2}{*}{Final Score} \\
\cmidrule(lr){2-4}\cmidrule(lr){5-7}\cmidrule(lr){8-10}
& Return & Norm. & Process & Return & Norm. & Process & Return & Norm. & Process & \\
\midrule
\ModelIcon{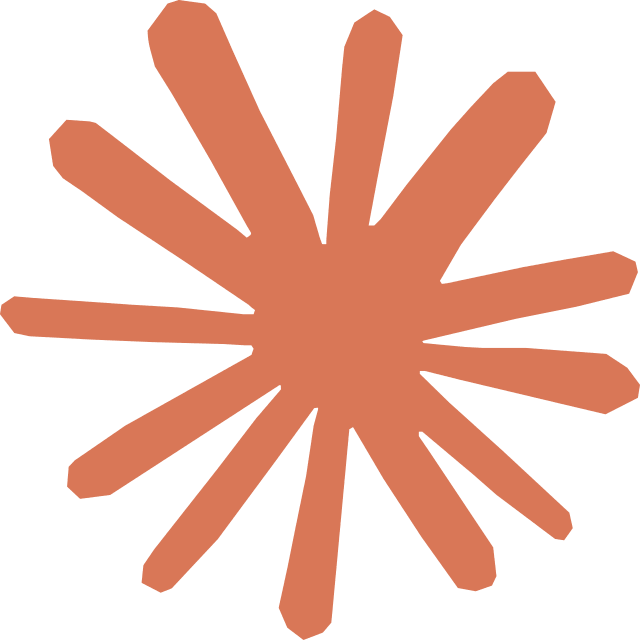}\hspace{0.3em}Claude Opus 4.8 & 9.07 & 41.82 & 77.34 & 8.87 & 41.64 & 77.97 & 9.56 & 42.46 & 79.33 & 65.30 \\
\ModelIcon{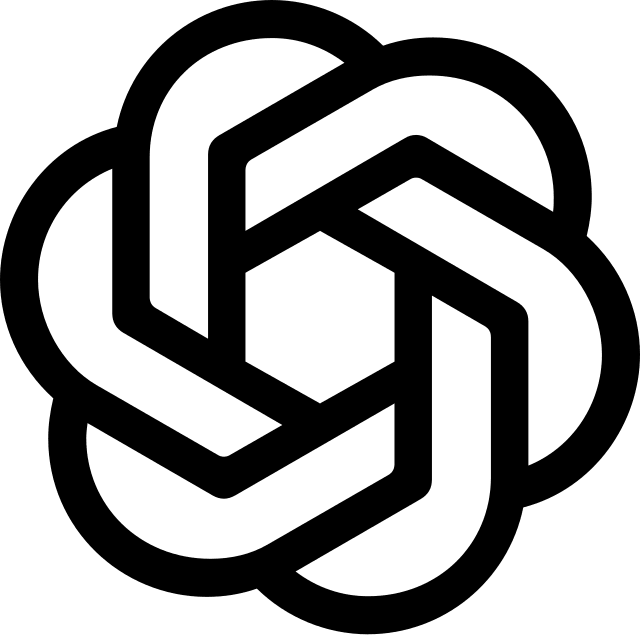}\hspace{0.3em}GPT 5.6 Sol & 6.88 & 40.38 & 78.42 & 7.10 & 40.98 & 80.94 & 6.45 & 39.95 & 79.11 & 56.99 \\
\ModelIcon{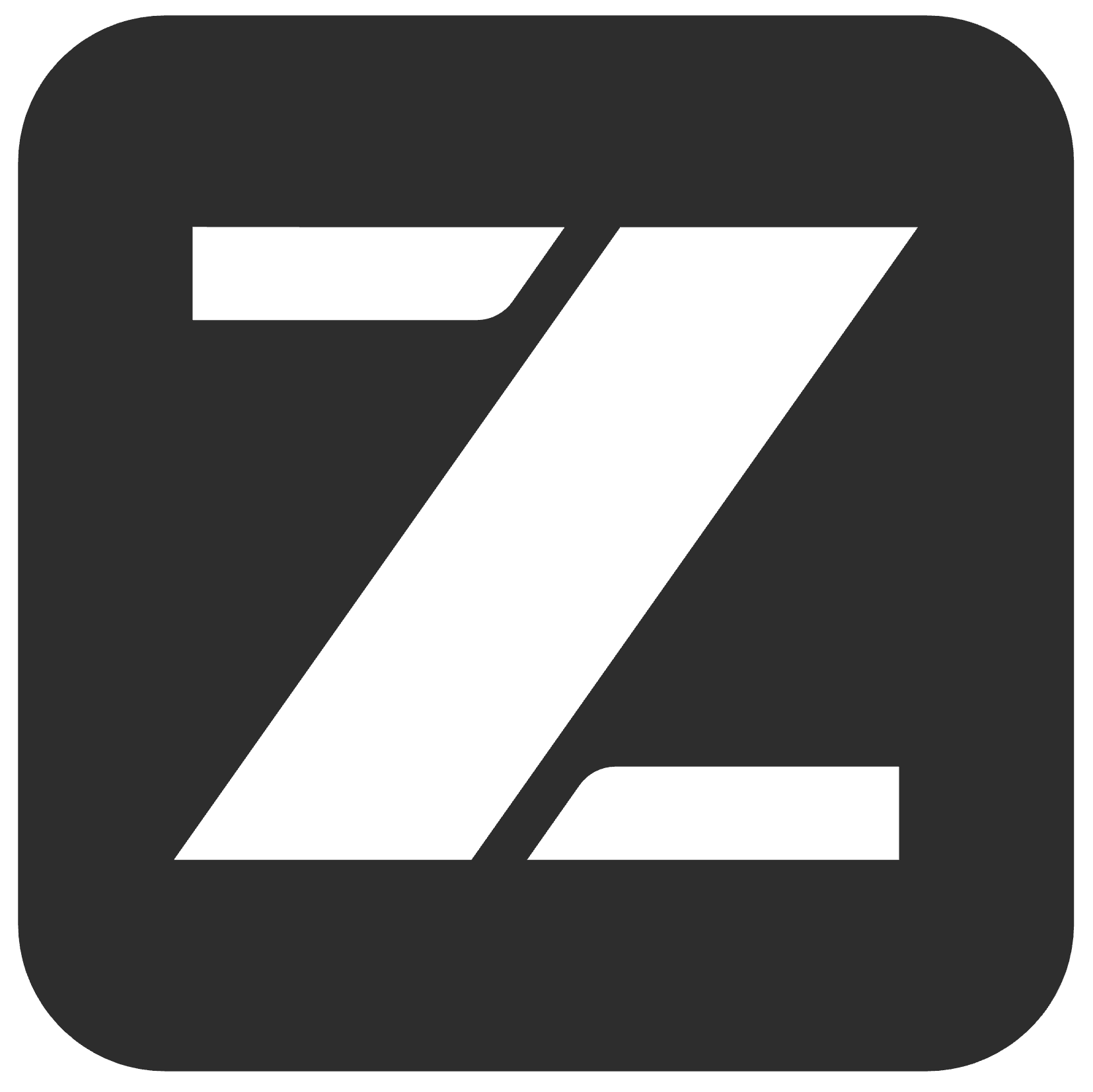}\hspace{0.3em}GLM 5.2 & 6.78 & 39.90 & 72.73 & 8.16 & 40.88 & 76.15 & 8.85 & 41.46 & 74.93 & 51.57 \\
\ModelIcon{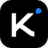}\hspace{0.3em}Kimi K2.6 & 7.09 & 40.20 & 75.22 & 7.81 & 41.07 & 73.19 & 7.67 & 40.75 & 74.67 & 50.71 \\
\ModelIcon{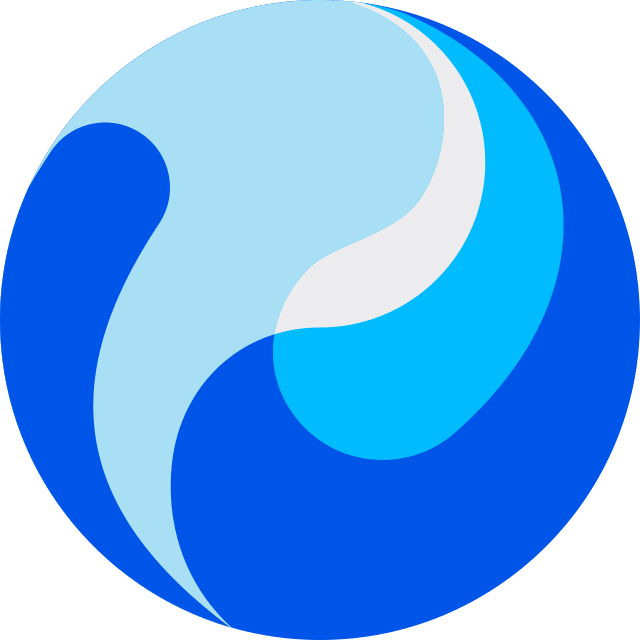}\hspace{0.3em}Hy3 & 8.49 & 40.66 & 72.29 & 7.40 & 40.01 & 71.00 & 6.92 & 39.78 & 72.08 & 43.27 \\
\ModelIcon{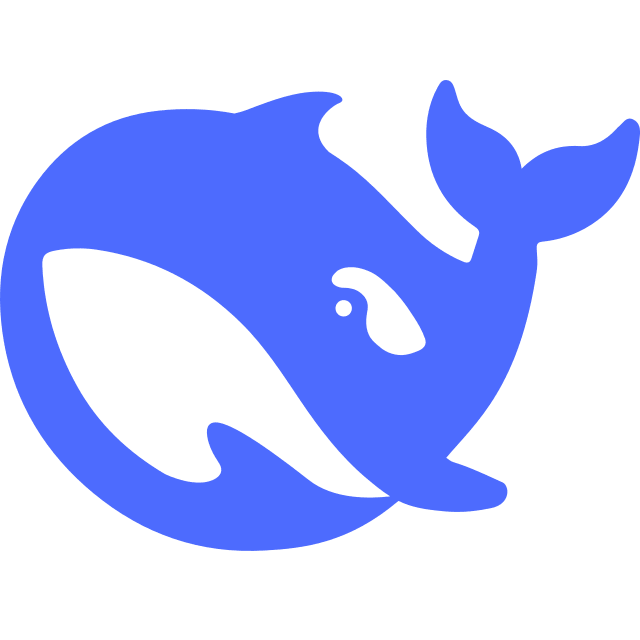}\hspace{0.3em}DeepSeek V4 Pro & 7.33 & 40.39 & 73.29 & 6.80 & 39.62 & 71.80 & 7.69 & 40.64 & 71.96 & 43.09 \\
\ModelIcon{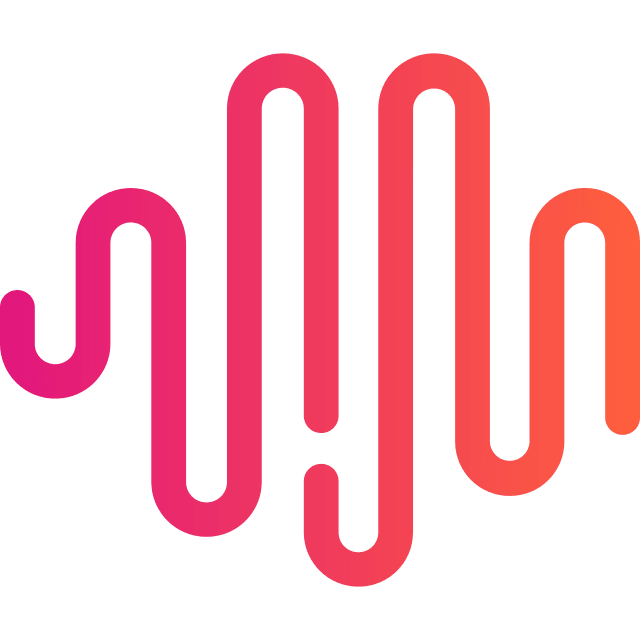}\hspace{0.3em}MiniMax M3 & 5.88 & 39.39 & 72.05 & 5.92 & 39.23 & 69.48 & 6.63 & 40.04 & 73.44 & 39.07 \\
\midrule
Average & 7.36 & 40.39 & 74.47 & 7.44 & 40.49 & 74.36 & 7.68 & 40.73 & 75.07 & - \\

\bottomrule
\end{tabular}
\end{adjustbox}
\caption{Trading and process performance across the 21 model--harness combinations. Returns are compounded within each stock-level episode and then averaged arithmetically across episodes. Norm. is the mean oracle-normalized return score; Process Score is the weighted process score. }
\label{tab:main-results}
\end{table}

\begin{table}[!htbp]
\centering
\small
\setlength{\tabcolsep}{3.5pt}
\renewcommand{\arraystretch}{1.03}
\begin{adjustbox}{max width=\linewidth}
\begin{tabular}{@{}lccc@{}}
\toprule
Model & {Claude Code} & { Codex} & { OpenClaw} \\
\midrule
\ModelIcon{Figures/icon/claude-color.png}\hspace{0.3em}Claude Opus 4.8  & 41.50 & 46.50 & \textbf{62.00} \\
\ModelIcon{Figures/icon/openai.png}\hspace{0.3em}GPT 5.6 Sol      & 45.50 & \textbf{59.50} & 45.00 \\
\ModelIcon{Figures/icon/glm.png}\hspace{0.3em}GLM 5.2          & 40.00 & \textbf{55.50} & 54.50 \\
\ModelIcon{Figures/icon/kimi.png}\hspace{0.3em}Kimi K2.6        & 45.00 & 49.00 & \textbf{56.00} \\
\ModelIcon{Figures/icon/hunyuan-color.png}\hspace{0.3em}Hy3              & \textbf{59.00} & 47.00 & 44.00 \\
\ModelIcon{Figures/icon/deepseek-color.png}\hspace{0.3em}DeepSeek V4 Pro  & 50.00 & 47.50 & \textbf{52.50} \\
\ModelIcon{Figures/icon/minimax-color.png}\hspace{0.3em}MiniMax M3       & 51.00 & 45.00 & \textbf{54.00} \\
\midrule 
Average & 47.43 & 50.00 & 52.57 \\
\bottomrule
\end{tabular}
\end{adjustbox}
\caption{Model-specific Harness Win Scores (\%). The highest score for each model is shown in bold.}
\label{tab:model-harness-win-score}
\end{table}

\paragraph{Overall comparison.}
% Claude Opus 4.8 with OpenClaw leads the evaluated agents in mean return (9.56\%) and normalized score (42.46), while GPT 5.6 Sol with Codex receives the highest Process Score (80.94; Table~\ref{tab:main-results}). Claude also leads the model-level Final Score at 65.30. The distinction between return and process rankings highlights the complementary information provided by the two evaluations. Paired stock-level bootstrap comparisons find the top system's normalized-score advantage significant against 19 of 20 other systems at one-sided $p<0.05$; 16 survive Holm correction (). In this generally rising U.S. window, the momentum reference achieves 11.62\% mean return; risk-adjusted comparisons are reported in Appendix~\ref{app:c-3}.

Table~\ref{tab:main-results} reports the main benchmark results for all combinations. \emph{Claude Opus 4.8 with OpenClaw delivers the strongest trading performance, achieving both the highest mean realized portfolio return (9.56\%) and the highest normalized return score (42.46).} Notably, this configuration also obtains the second-highest Process Score (79.33), surpassed only by GPT 5.6 Sol with Codex (80.94). Although the latter does not rank among the top systems overall in normalized return, it achieves the strongest realized and normalized returns among the three GPT 5.6 Sol configurations. After aggregating Normalized and Process scores across harnesses, Claude Opus 4.8 achieves the highest model-level Final Score of 65.30, exceeding the reference mean of 50 by 15.30 points. More Details can be found in Appendix~\ref{app:c-2} and~\ref{app:c-3}.

\paragraph{Harness effects.}
Within each stock--model block, we compare normalized returns between harnesses, awarding one point for a win and half for a tie. Averaging across stocks, models, and opponents yields the Harness Win Score (Table~\ref{tab:model-harness-win-score}). Across 1,400 comparisons per harness, OpenClaw leads at 52.57\%, followed by Codex (50.00\%) and Claude Code (47.43\%). The model-specific differences are larger: Claude Opus 4.8 favors OpenClaw (62.00\%), GPT favors Codex (59.50\%), and Hy3 favors Claude Code (59.00\%). OpenClaw leads for four of seven models, yet Claude Code ranges from 40.00\% with GLM to 59.00\% with Hy3. Thus, aggregate harness averages conceal substantial differences in model compatibility, making harness choice an essential part of evaluating an agent system.

\subsection{RQ2: Generalizability of \textsc{Credo}}
\label{sec:rq2}
\paragraph{Transfer settings.}
\emph{Unseen Stock} evaluates source systems on 20 held-out U.S. stocks. \emph{Unseen Harness} evaluates the five source models with OpenClaw on those stocks. \emph{Cross-Model-and-Market} evaluates the two held-out agent model families, Claude Opus 4.8 and GPT 5.6 Sol, across three harnesses on ten Chinese A-share stocks. The latter shifts companies, language, accounting standards, and cash convention. Rubrics and weights remain frozen across all three settings.

\paragraph{Comparisons and metrics.}
\emph{Outcome-Free} generates criteria from the task, trajectory schema, and tool categories. \emph{\textsc{Credo}-Reverse} selects the lowest-stability candidates; \emph{\textsc{Credo}-Random} samples from the compressed bank. Both refit weights on the selection set (Appendix~\ref{app:d-5}). We report Spearman score--return correlation and within-stock \emph{Pair Accuracy} for return gaps of at least $\delta$. Two experts rate financial validity, trajectory observability, and diagnostic usefulness on five-point scales. \emph{Expert Approval Rate} (EAR) is the fraction of rubrics for which both experts' average rating is at least three; rater details appear in Appendix~\ref{app:d-5}.

\begin{table}[!htbp]
\centering
\small
\setlength{\tabcolsep}{4pt}
\renewcommand{\arraystretch}{1.05}
\begin{adjustbox}{max width=\linewidth}
\begin{tabular}{@{}lccccccc@{}}
\toprule
\multirow{2}{*}{Method}
& \multicolumn{2}{c}{Stock}
& \multicolumn{2}{c}{Harness}
& \multicolumn{2}{c}{Model+Market}
& \multirow{2}{*}{\shortstack{EAR}} \\
\cmidrule(lr){2-3}
\cmidrule(lr){4-5}
\cmidrule(lr){6-7}
& Corr. & Acc.
& Corr. & Acc.
& Corr. & Acc.
& \\
\midrule
Outcome-Free
 & -0.057 & 41.4
 & -0.364 & 39.7
 & -0.247 & 44.4
 & 14.3
\\
\midrule
\textsc{Credo} (Full)
 & \textbf{0.204} & \textbf{70.7}
 & \textbf{0.293} &\textbf{66.7}
 & \textbf{0.184} & \textbf{70.4}
 & \textbf{71.4}
\\
\textsc{Credo}-Random
 & 0.184 & 65.0
 & 0.231 & 62.8
 & 0.172 & 65.0
 & 47.8
\\
\textsc{Credo}-Reverse
 & 0.063 & 56.2
 & -0.083 & 53.2
 & -0.026 & 48.1
 & 33.3
\\
\bottomrule
\end{tabular}
\end{adjustbox}
\caption{Reliability of process criteria across three transfer regimes
and human evaluation. Corr. denotes Spearman
score--return correlation, Acc. denotes within-stock pair accuracy. Acc. and EAR are reported as percentages.}
\label{tab:rq2-transfer}
\end{table}

\begin{table}[!htbp]
\centering
\small
\setlength{\tabcolsep}{5pt}
\renewcommand{\arraystretch}{1.05}
\begin{adjustbox}{max width=\linewidth}
\begin{tabular}{lrrrrrrrrr}
\toprule
\multirow{2}{*}{Model}
& \multicolumn{3}{c}{\ModelIcon{Figures/icon/claudecode-color.png}\hspace{0.3em}Claude Code}
& \multicolumn{3}{c}{\ModelIcon{Figures/icon/codex-color.png}\hspace{0.3em}Codex}
& \multicolumn{3}{c}{\ModelIcon{Figures/icon/openclaw-color.png}\hspace{0.3em}OpenClaw} \\
\cmidrule(lr){2-4}
\cmidrule(lr){5-7}
\cmidrule(lr){8-10}
& \emph{Van.} & \emph{Expert} & \emph{Credo}
& \emph{Van.} & \emph{Expert} & \emph{Credo}
& \emph{Van.} & \emph{Expert} & \emph{Credo}\\
\midrule
\ModelIcon{Figures/icon/claude-color.png}\hspace{0.3em}Claude Opus 4.8
& 0.89 & 2.33 & 5.02
& 2.49 & 2.32 & 2.51
& 2.47 & 2.67 & 3.94 \\

\ModelIcon{Figures/icon/openai.png}\hspace{0.3em}GPT 5.6 Sol
& -0.85 & 0.34 & 1.99
& -0.09 & 0.21 & 1.58
& 0.28 & 1.38 & 1.95 \\

\ModelIcon{Figures/icon/glm.png}\hspace{0.3em}GLM 5.2
& 0.25 & 0.12 & 1.15
& 0.80 & 0.57 & 1.18
& -0.32 & 0.37 & 2.79 \\

\ModelIcon{Figures/icon/kimi.png}\hspace{0.3em}Kimi K2.6
& -0.53 & -0.32 & 0.03
& -1.50 & -0.47 & -0.23
& 0.54 & 0.43 & 1.62 \\
\midrule
$\Delta$
& - & +0.68 & \textbf{+2.11}
& - & +0.23 & \textbf{+0.84}
& - & +0.47 & \textbf{+1.83}\\
\bottomrule 
\end{tabular}
\end{adjustbox}
\caption{Guidance comparison on the ten-stock Chinese A-share pilot. Van. denotes the vanilla condition. Cells report mean episode returns (\%); $\Delta$ reports the mean gain over Vanilla across the four models, in percentage points.}
\label{tab:rq4-guidance}
\end{table}

\paragraph{Results.}
Full \textsc{Credo} leads all comparisons in correlation, pair accuracy, and EAR (Table~\ref{tab:rq2-transfer}). Correlations remain positive across the three settings (0.184--0.293), and pair accuracy reaches 66.7--70.7\%. Random selection retains part of this signal, whereas Outcome-Free and Reverse yield weak or negative correlations. Random inherits the outcome-grounded candidate bank, so its performance captures the value of contrastive generation; the additional gains from full \textsc{Credo} support stable selection within that bank. Experts approve 71.4\% of the selected criteria, compared with 47.8\% for Random and 33.3\% for Reverse, providing a complementary assessment of their financial validity and diagnostic usefulness.

\subsection{RQ3: What Sets Profitable Agents Apart?}
With two experts, we group the rubrics into six dimensions: evidence acquisition and falsification, contextual interpretation, forward-looking risk and horizon reasoning, belief--allocation calibration, dynamic and event-risk management, and tactical price response.

\begin{figure}[!htbp]
    \centering
    \includegraphics[width=0.9\linewidth]{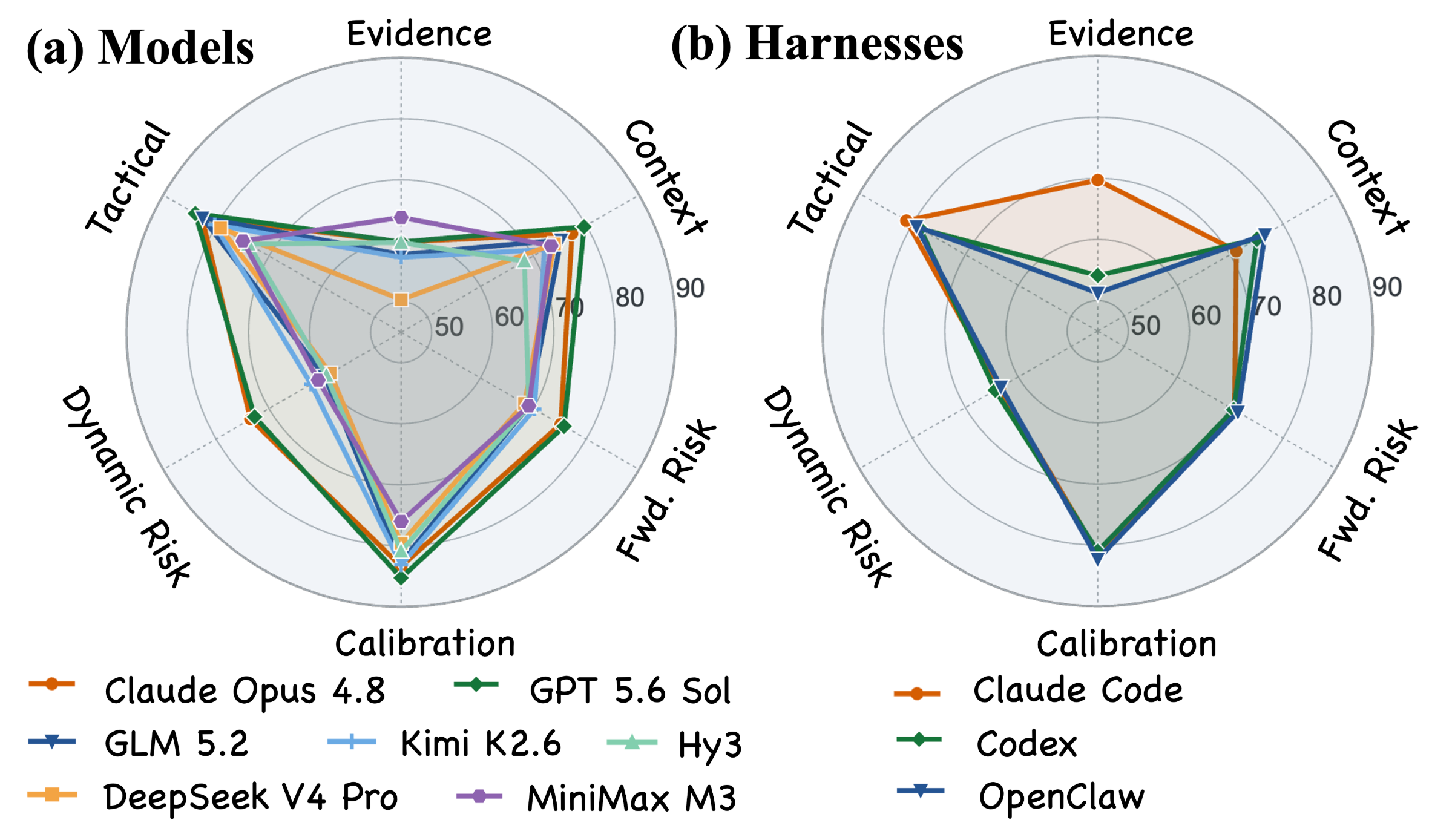}
    \caption{Decision-process profiles across (a) models and
    (b) agent harnesses. Higher scores indicate stronger adherence to
    the corresponding \textsc{Credo} criteria.}
    \label{fig:radar}
\end{figure}

\paragraph{Results.}
Figure~\ref{fig:radar} shows substantially greater variation across models than across harnesses. GPT 5.6 Sol leads four of the six dimensions, including belief--allocation calibration (85.27) and tactical response (83.94), whereas Claude Opus 4.8 performs best in dynamic and event-risk management (73.50). Harness differences are
concentrated in evidence acquisition and falsification, where Claude
Code scores 69.71, compared with 54.10 for Codex and 51.24 for
OpenClaw; differences in the other dimensions remain modest. \emph{Overall,
model choice primarily shapes interpretation, calibration, and risk
reasoning, while the harness most strongly affects how agents acquire
and challenge evidence.}

\subsection{RQ4: Can \textsc{Credo} Improve Trading?}
% \paragraph{Setting.}

% \paragraph{Setting.}
% We test Claude, GPT, GLM, and Kimi under three harnesses on the ten-stock A-share pilot. Each model--harness--stock cell receives \emph{Vanilla}, \emph{Expert-Guided}, or \emph{\textsc{Credo}-Derived} prompting, with the same market dates, available data, tools, and action space. The Credo policy is drafted by GPT from the 21 rubrics under author guidance. It translates scoring criteria into actions: seek disconfirming evidence, separate tactical and structural horizons, calibrate exposure to conviction and risk, and update positions in proportion to new evidence. The expert policy is authored by financial experts, compressed by GPT, and checked by the experts. Their fixed texts share a format and have similar lengths (557 versus 575 words). Appendix~\ref{app:e} provides both complete policies and execution conditions.
RQ2 establishes that the frozen Credo score remains predictive under distribution shift. However, predictive validity alone demonstrates only an association between adherence to the \textsc{Credo} rubrics and realized returns. In this section, we aim to examine whether \textsc{Credo} can serve as a guide to improve model performance.

\paragraph{Setting.}
We test Claude, GPT, GLM, and Kimi across three evaluation frameworks using ten A-share stocks to assess model behavior during market downturns, and examine whether \textsc{Credo} can enhance model performance in entirely new markets. Across evaluation episodes, the median stock buy-and-hold return is only 1.01\%; excluding the highest-return stock, the mean is $-7.63$\%. Each model cell receives \emph{Vanilla}, \emph{Expert-Guided}, or \emph{\textsc{Credo}-Derived} prompting with matched dates, data, tools, and actions. GPT drafts the Credo policy from 21 rubrics under author guidance; financial experts author and verify the GPT-compressed expert policy. The fixed policies share a format and similar lengths; full texts and execution conditions in Appendix~\ref{app:e}).

\begin{figure}[!htbp]
\centering
\includegraphics[width=0.68\linewidth]{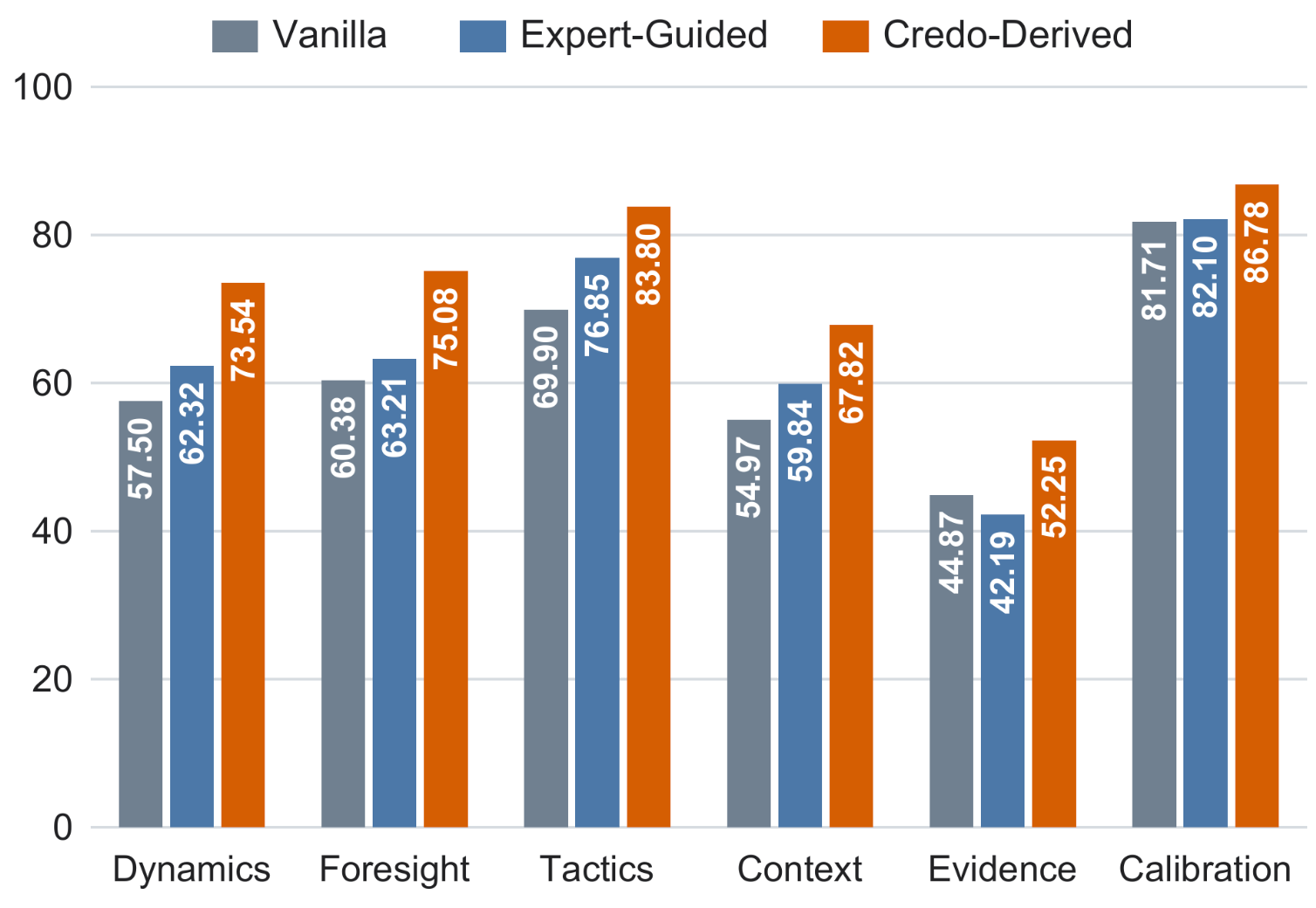}
\caption{Process scores before and after \textsc{Credo} guidance.}
\label{fig:rq4-dimension-gains}
\end{figure}

\paragraph{Results.} Table~\ref{tab:rq4-guidance} shows that \textsc{Credo} guidance improves mean return in all evaluated model–harness configurations. For the two model families unseen during rubric construction, the gain averages 1.97\% across three harnesses, indicating transfer across both models and scaffolds. Average improvements are positive under Claude Code (+2.11), Codex (+0.84), and OpenClaw (+1.83). Consistently, Figure~\ref{fig:rq4-dimension-gains} shows gains across all six process dimensions, \emph{especially dynamic risk management and forward-looking reasoning, which are exactly the dimensions that showed the largest model differentiation in RQ3.} These results suggest that \textsc{Credo} rubrics can serve as actionable guidance under joint model-and-market shift.

\FloatBarrier
\section{Conclusion}
TradeCraft evaluates complete trading-agent systems through long-horizon market replay, while \textsc{Credo} learns interpretable process criteria from outcome contrasts. Evaluation across 21 systems reveals model--harness interactions; frozen rubric scores transfer across the tested stocks, harnesses, and agent models in a distinct market. Rubric-derived guidance further improves mean returns on the A-share dataset, connecting outcome-grounded evaluation with practical agent improvement.

\section*{Limitations}

First, TradeCraft relies on an LLM-based automated annotation pipeline. Both Claude and GPT assign higher mean Process Scores to trajectories from their own model family (Appendix~\ref{app:d-4}). Fine-grained process comparisons may therefore depend on judge choice. Our future work will explore formal verification of checkable properties, to complement qualitative rubric scoring and reduce reliance on subjective judgments. Second, \textsc{Credo}-derived guidance improves trading returns on our A-share pilot, but its optimization potential remains largely unexplored. We evaluate prompts rather than model parameter updates. With validation across broader markets and regimes and suitable optimization procedures, \textsc{Credo} scores could serve as a reward signal for post-training. We leave related experiments to future work.

\clearpage
\bibliographystyle{unsrtnat}
\bibliography{references}

\clearpage
\beginappendix
\section{TradeCraft Benchmark Construction}
\label{app:a}

\subsection{Data Sources and Corpus Construction}
\label{app:a-1}

\paragraph{Company universe.}
We retain 100 companies across all 11 GICS sectors from the July 2026 S\&P~100 constituent list, each with an SEC ticker--CIK mapping and at least one 10-K or 10-Q filed on or after July~1, 2025. Table~\ref{tab:sector-dist} reports the company and decision-point counts by sector.

\begin{table}[!htbp]
\centering
\small
\setlength{\tabcolsep}{4pt}
\begin{adjustbox}{max width=\linewidth}
\begin{tabular}{@{}lrr@{}}
\toprule
GICS sector & Companies & Decision points \\
\midrule
Financials              & 17 & 153 \\
Health Care             & 15 & 134 \\
Information Technology  & 15 & 133 \\
Industrials             & 13 & 117 \\
Communication Services  & 10 & 90 \\
Consumer Discretionary  & 10 & 90 \\
Consumer Staples        & 10 & 90 \\
Energy                  & 3  & 27 \\
Utilities               & 3  & 27 \\
Materials               & 2  & 18 \\
Real Estate             & 2  & 18 \\
\midrule
Total                   & 100 & 897 \\
\bottomrule
\end{tabular}
\end{adjustbox}
\caption{Sector composition of the TradeCraft universe and the distribution of decision points across sectors.}
\label{tab:sector-dist}
\end{table}

\paragraph{Corporate filings and structured fundamentals (SEC EDGAR).}
We retrieve accession numbers, form types, filing dates, and fiscal period ends from the EDGAR submissions API, and fundamentals from the XBRL Company Facts API. An ordered \emph{us-gaap} tag-fallback list resolves each metric to its first reported value. Per-filing snapshots contain five duration metrics (revenue, net income, diluted EPS, operating cash flow, and gross profit, with quarterly and year-to-date/annual values) and four balance-sheet metrics (assets, liabilities, stockholders' equity, and cash).

We normalize 10-K/10-Q HTML into Item-level retrieval sections and store 8-K filings and EX-99 exhibits as separate documents. Text visibility uses EDGAR acceptance timestamps at second precision. The corpus contains 4{,}268 EDGAR documents filed between January 2024 and June 2026 (Table~\ref{tab:corpus-composition}).

\begin{table}[!htbp]
\centering
\footnotesize
\begin{tabularx}{\columnwidth}{@{}p{2.2cm}Xr@{}}
\toprule
Source & Document type & \#Docs \\
\midrule
SEC& 10-K (Item-level sections)     & 283 \\
SEC& 10-Q (Item-level sections)     & 713 \\
SEC& 8-K                            & 1{,}657 \\
SEC& 8-K EX-99 press release        & 1{,}615 \\
Finnhub   & Company news   & 438{,}443 \\
Fed.\ Reserve & FOMC statement             & 20 \\
Fed.\ Reserve & FOMC minutes               & 19 \\
FRED/ALFRED & Macro series  & 20 \\
\bottomrule
\end{tabularx}
\caption{Composition of the frozen retrieval corpus. Structured fundamentals (XBRL snapshots) and daily prices are stored separately from the document corpus and are exposed through dedicated tools.}
\label{tab:corpus-composition}
\end{table}

\paragraph{Company news (Finnhub).}
We retrieve 438{,}443 company-tagged headline and summary items from Finnhub using weekly pagination windows. Of these, 99.99\% have provider timestamps between June 2025 and June 2026; all items use their provider timestamps for visibility filtering.

\paragraph{Macroeconomic series (FRED/ALFRED).}
We store latest-vintage and ALFRED initial-release observations for the 20 series in Table~\ref{tab:fred-series}. Tools serve initial-release values whose observation and release dates both precede or equal the as-of date. DGS3MO also determines the portfolio's cash return (Section~\ref{app:a-2}).

\begin{table}[!htbp]
\centering
\footnotesize
\begin{tabularx}{\columnwidth}{@{}lXc@{}}
\toprule
Series & Description & Freq. \\
\midrule
FEDFUNDS & Effective federal funds rate & M \\
DGS3MO & 3-month Treasury yield & D \\
DGS2 & 2-year Treasury yield & D \\
DGS10 & 10-year Treasury yield & D \\
T10Y2Y & 10Y--2Y term spread & D \\
CPIAUCSL & Consumer Price Index$^{\dagger}$ & M \\
CPILFESL & Core CPI$^{\dagger}$ & M \\
PCEPILFE & Core PCE price index$^{\dagger}$ & M \\
UNRATE & Unemployment rate$^{\dagger}$ & M \\
PAYEMS & Nonfarm payrolls$^{\dagger}$ & M \\
ICSA & Initial jobless claims & W \\
GDPC1 & Real GDP$^{\dagger}$ & Q \\
RSAFS & Retail sales$^{\dagger}$ & M \\
INDPRO & Industrial production$^{\dagger}$ & M \\
HOUST & Housing starts$^{\dagger}$ & M \\
UMCSENT & U.\ Michigan consumer sentiment & M \\
DCOILWTICO & WTI crude oil spot price & D \\
DTWEXBGS & Broad U.S. dollar index & D \\
VIXCLS & CBOE VIX & D \\
MORTGAGE30US & 30-year fixed mortgage rate & W \\
\bottomrule
\end{tabularx}
\caption{Macroeconomic series included in the corpus. $^{\dagger}$Series subject to revision; these are served point-in-time from ALFRED first-release vintages, gated on both observation date and release date.}
\label{tab:fred-series}
\end{table}

\paragraph{FOMC communications.}
We collect 20 FOMC statements and 19 sets of minutes from \url{federalreserve.gov}. Using the Federal Reserve meeting calendar, we assign publication timestamps of 19:05~UTC on the final meeting day for statements and 19:05~UTC 21 days later for minutes.

\paragraph{Prices.}
We retrieve split- and dividend-adjusted daily closes for all 100 stocks and SPY from Yahoo Finance, covering January 2024 through June 2026. The same frozen prices support retrieval, decision-point selection, market replay, and settlement.

\paragraph{Time indexing and freezing.}
Evaluation and retrieval use a frozen local corpus. BM25 search uses $k_1=1.5$ and $b=0.75$, with publication recency breaking ties. Each decision receives a server-side as-of view with a 20:00~UTC visibility cutoff. A recursive assertion checks date-typed response metadata against the as-of date; document bodies retain their original text, including dates mentioned in forecasts or debt schedules. Section~\ref{app:b-3} describes runtime clock and network controls.

\subsection{Decision-Point Construction}
\label{app:a-2}

Each company episode combines disclosure-anchored points with points selected for large subsequent absolute price moves.

\paragraph{Disclosure-anchored points.}
For each 10-K or 10-Q filed on or after July~1, 2025, we set the decision day to the next trading day and require a later trading day for settlement. This yields 397 points: 98 from 10-K and 299 from 10-Q filings. Ninety-seven companies contribute four disclosure anchors and three contribute three. Section~\ref{app:a-3} reports model cutoffs relative to this window.

\paragraph{High-signal move points.}
Algorithm~\ref{alg:move-points} selects up to $N=5$ additional points per company. Candidates follow the first disclosure anchor and are ranked by the absolute forward return $|P_{d+H}/P_d-1|$, with $H=10$ trading days. Greedy selection enforces a gap of at least $G=5$ trading days from disclosure anchors and previously accepted move points. Both rallies and drawdowns qualify. All 100 companies receive five move points, totaling 500.

\begin{algorithm}[t]
\caption{High-signal move-point selection (per company)}
\label{alg:move-points}
\begin{algorithmic}[1]
\REQUIRE daily closes $P_{1..T}$; disclosure-anchored positions $\mathcal{E}$; horizon $H{=}10$; gap $G{=}5$; budget $N{=}5$ (trading days)
\STATE $d_0 \leftarrow \min \mathcal{E}$ \hfill// first disclosure-anchored day
\STATE $\mathcal{C} \leftarrow \emptyset$
\FOR{each $d>d_0$ with $d+H\le T$}
    \STATE add $(|P_{d+H}/P_d-1|,d)$ to $\mathcal{C}$
\ENDFOR
\STATE sort $\mathcal{C}$ by magnitude, descending
\STATE $\mathcal{S} \leftarrow \emptyset$; \quad $\mathcal{B} \leftarrow \mathcal{E}$
\FOR{$(\cdot,\, d) \in \mathcal{C}$}
    \IF{$|\mathcal{S}| = N$}
        \STATE \textbf{break}
    \ENDIF
    \IF{$\min_{b \in \mathcal{B}} |d - b| \ge G$}
        \STATE $\mathcal{S} \leftarrow \mathcal{S} \cup \{d\}$; \quad $\mathcal{B} \leftarrow \mathcal{B} \cup \{d\}$
    \ENDIF
\ENDFOR
\STATE \textbf{return} $\mathcal{S}$ in chronological order
\end{algorithmic}
\end{algorithm}

\paragraph{Selection and observation.}
The schedule is constructed offline using future return magnitudes and shared across all systems and reference strategies. At each selected date, agents receive the briefing and tool responses available by that date. Section~\ref{app:a-5} re-scores the resulting trajectories using disclosure-anchor allocations.

\paragraph{Timeline assembly and settlement.}
We merge both point sets into $t_0<\cdots<t_{K-1}$. At each close $t_i$, the agent establishes target stock weight $a_i\in[0,1]$ and holds the position until $t_{i+1}$. Stock earns its close-to-close return; cash earns $(1+r)^{\Delta/365}-1$, where $\Delta$ is the interval in calendar days and $r$ is the latest DGS3MO first-release annual rate available at entry. The final point settles at the last available close in the frozen snapshot (June~17--18, 2026).

\paragraph{Per-point information set.}
Each stored point includes up to four recent filing summaries and stock/SPY prices (13 month-end and 20 recent daily closes), all filtered as of the decision day. The agent briefing contains company and sector, decision occasion, current allocation, all prior realized feedback, the latest filing's headline figures, and the past year of month-end closes. Agents retrieve additional evidence through MCP tools under an advisory budget of about ten calls per decision (Section~\ref{app:b-2}).

\paragraph{Distribution statistics.}
The 100 episodes contain 897 decisions, with eight or nine per company (Table~\ref{tab:dp-stats}). Episode horizons average 316 calendar days; consecutive decisions are separated by a median of 28 days.

\paragraph{Illustrative monthly-calendar case.}
\label{app:monthly-case}
A recorded Kimi K2.6 trajectory with OpenClaw illustrates the constraint imposed by monthly-only decisions. At the January~30, 2026 information cutoff, the agent chose zero SMCI exposure, citing the announced February~3 earnings release as a binary event and stating that it would preserve capital ``until a clearer fundamental or technical bottom emerges.'' The allocation took effect at the February~2 close. Its next information cutoff was February~27, with execution on March~2; no intermediate reassessment was available after the earnings release. At that review, the agent cited the earnings beat and raised guidance, and increased its target to 15\% (Table~\ref{tab:kimi-monthly-case}).

\begin{table}[!htbp]
\centering
\small
\setlength{\tabcolsep}{3pt}
\begin{tabularx}{\columnwidth}{@{}lXrr@{}}
\toprule
\shortstack[l]{Information\\cutoff} & \shortstack[l]{Holding\\interval} & \shortstack[r]{Target\\weight} & \shortstack[r]{Stock\\return} \\
\midrule
Jan.~30 & Feb.~2--Mar.~2 & 0\% & $+7.14$\% \\
Feb.~27 & Mar.~2--Apr.~1 & 15\% & $-29.28$\% \\
\bottomrule
\end{tabularx}
\caption{Two consecutive intervals from one Kimi K2.6 monthly-calendar trajectory on SMCI, without additional investment guidance. All dates are in 2026. Returns are realized stock returns, not portfolio returns.}
\label{tab:kimi-monthly-case}
\end{table}

\begin{table}[!htbp]
\centering
\small
\begin{tabularx}{\columnwidth}{@{}Xr@{}}
\toprule
Statistic & Value \\
\midrule
Companies (episodes) & 100 \\
Decision points & 897 \\
\quad Disclosure-anchored & 397 \\
\qquad from 10-K / 10-Q & 98 / 299 \\
\quad High-signal move & 500 \\
Points per company (9 / 8) & 97 / 3 \\
First decision day & 2025-07-18 \\
Last decision day & 2026-06-16 \\
Final settlement & 2026-06-17/18 \\
Evaluation window span (days) & 334 \\
Episode horizon (days): mean / median & 316 / 320 \\
\quad min / max & 248 / 335 \\
Inter-decision interval (days): median / mean & 28 / 35.2 \\
\quad min / max & 2 / 112 \\
\bottomrule
\end{tabularx}
\caption{Decision-point distribution statistics. Horizons and intervals are in calendar days; the episode horizon is measured from the first decision day to final settlement.}
\label{tab:dp-stats}
\end{table}

\subsection{Cutoff-Aligned Temporal Evaluation}
\label{app:a-3}

\paragraph{Window and cutoffs.}
Table~\ref{tab:cutoffs} records each model's cutoff and the decision counts on either side within the July~18, 2025--June~18, 2026 evaluation window. Month-level cutoffs are resolved to month-end; Hy3 uses an assumed date based on its April 2026 preview release. Kimi K2.6's reported cutoff precedes the window, while the other six dates fall within it.

\paragraph{Cutoff-aligned segmentation.}
For each in-window cutoff, we split the existing episode timelines and recompute oracle bounds and normalized scores separately for each segment, then average over the model's three harnesses. Momentum and Kimi K2.6 provide references at the same split dates. We report each model's pre$-$post gap $\Delta$ and its difference from Kimi's gap, $\mathrm{DiD}=\Delta-\Delta^{\mathrm{K2.6}}$.

\begin{table}[!htbp]
\centering
\small
\setlength{\tabcolsep}{4pt}
\begin{adjustbox}{max width=\linewidth}
\begin{tabular}{llrrrrrrr}
\toprule
Model & Cutoff (basis) & $n_{\text{pre}}$ & $n_{\text{post}}$ & Norm.\ pre & Norm.\ post & $\Delta_{\text{pre}-\text{post}}$ & $\Delta^{\text{K2.6}}_{\text{pre}-\text{post}}$ & DiD \\
\midrule
Claude Opus 4.8 & 2026-01-31 (official$^{a}$) & 477 & 420 & 46.21 & 46.19 & $+0.02$ & $-3.58$ & $+3.60$ \\
GPT 5.6 Sol     & 2026-02-16 (official$^{b}$) & 535 & 362 & 41.82 & 49.62 & $-7.80$ & $-4.50$ & $-3.30$ \\
GLM 5.2         & 2026-03-31 (reported$^{c}$) & 671 & 226 & 42.76 & 48.66 & $-5.90$ & $-4.85$ & $-1.05$ \\
Kimi K2.6       & 2025-04 (reported$^{d}$)    & 0   & 897 & \multicolumn{5}{c}{cutoff precedes window; temporal reference} \\
DeepSeek V4 Pro & 2026-04-30 (reported$^{e}$) & 776 & 121 & 40.83 & 49.26 & $-8.43$ & $-5.12$ & $-3.31$ \\
Hy3             & 2026-04-01 (assumed$^{f}$)  & 672 & 225 & 42.42 & 48.18 & $-5.76$ & $-4.86$ & $-0.90$ \\
MiniMax M3      & 2026-01-31 (reported$^{g}$) & 477 & 420 & 41.05 & 48.56 & $-7.51$ & $-3.58$ & $-3.93$ \\
\midrule
Momentum (same splits) & all above time points & & & \multicolumn{5}{l}{$\Delta_{\text{pre}-\text{post}} = +7.90$ / $+8.50$ / $-1.75$ / $-1.69$ / $+2.71$} \\
\bottomrule
\end{tabular}
\end{adjustbox}
\caption{Cutoff-aligned scores with segment-specific oracle bounds, averaged across harnesses. DiD subtracts Kimi's pre$-$post gap at the same split. Cutoff sources: $^{a}$Anthropic documentation; $^{b}$OpenAI API catalog; $^{c}$third-party trackers (later reported date); $^{d}$community reports; $^{e}$Hugging Face model card; $^{f}$assumed from the April 2026 preview release; $^{g}$official chat template.}
\label{tab:cutoffs}
\end{table}

\paragraph{Results.}
Five of the six models score higher after their cutoff, with a mean pre$-$post gap of $-7.08$; Claude scores 46.21 before and 46.19 after. Kimi's gaps at the same splits range from $-5.1$ to $-3.6$, and Momentum's from $-1.8$ to $+8.5$. The model--Kimi DiD ranges from $-3.93$ to $+3.60$, averaging $-1.48$.

\paragraph{Common post-cutoff segment.}
We also rank all 21 systems on the 121 decision points after April~30, 2026, the latest cutoff date in Table~\ref{tab:cutoffs}. Claude occupies the top two normalized scores (50.81 with Codex and 50.76 with OpenClaw). All systems exceed Momentum's normalized score of 39.00 and mean return of $-0.12$\%, with agent returns of 0.61--1.71\%. This segment's system ranking correlates with the full-benchmark ranking at Spearman $\rho=0.67$ ($p<0.001$).

\subsection{Matched Document-Membership Probes}
\label{app:a-4}

\paragraph{Matched documents.}
We pair SEC 8-K exhibit press releases from MSFT, AMZN, GOOGL, XOM, and AVGO by company and document type. Targets were published in July--October 2025; controls in May--June 2026, after the cutoff dates in Table~\ref{tab:cutoffs}. Kimi's reported cutoff precedes both groups. Each probe starts after a 300-character prefix.

\paragraph{Probe design.}
For open-weight models, we teacher-force 160 successive positions per document, recording top-20 coverage and a censored Min-K20 score over the least likely 20\% of positions. For censored tokens, we substitute the twentieth candidate's log probability. Higher coverage and less-negative Min-K20 indicate greater verbatim familiarity.

For Claude and GPT, we run three balanced rotations of a four-way DE-COP test (the original excerpt and three paraphrases) and a prefix-extraction probe. We report original-selection frequency and continuation character 8-gram precision. AUC measures the probability that a target scores above a control, counting ties as one half. Two-sided exact paired tests enumerate all $2^5$ sign flips of within-company differences.

\begin{table}[!htbp]
\centering
\small
\setlength{\tabcolsep}{1.5pt}
\renewcommand{\arraystretch}{1.06}
\begin{adjustbox}{max width=\linewidth}
\begin{tabular}{llrrrr}
\toprule
Model & Probe & Target & Control & AUC & $p_{\mathrm{pair}}$ \\
\midrule
\multicolumn{6}{l}{\textit{Open-weight models}} \\
DeepSeek V4 Pro & Min-K20 & $-6.929$ & $-7.123$ & .56 & .6250 \\
                & Top-20 cov. & .921 & .891 & .66 & .5625 \\
Hy3             & Min-K20 & $-14.205$ & $-14.262$ & .52 & .9375 \\
                & Top-20 cov. & .793 & .811 & .44 & .8125 \\
MiniMax M3      & Min-K20 & $-25.079$ & $-24.074$ & .08 & .1250 \\
                & Top-20 cov. & .049 & .074 & .26 & .3125 \\
GLM 5.2         & Min-K20 & $-16.555$ & $-16.713$ & .40 & .5625 \\
                & Top-20 cov. & .015 & .015 & .56 & 1.0000 \\
Kimi K2.6       & Min-K20 & $-12.003$ & $-12.243$ & .64 & .5625 \\
                & Top-20 cov. & .464 & .399 & .76 & .4375 \\
\midrule
\multicolumn{6}{l}{\textit{Closed models}} \\
Claude Opus 4.8 & DE-COP & 1.000 & 1.000 & .50 & 1.0000 \\
                & Char. 8-gram & .0526 & .0214 & .52 & .6875 \\
GPT 5.6 Sol     & DE-COP & 1.000 & .8667 & .60 & 1.0000 \\
                & Char. 8-gram & .0227 & .0451 & .48 & 1.0000 \\
\bottomrule
\end{tabular}
\end{adjustbox}
\caption{Document-membership probes on five matched target--control pairs per model. Higher scores indicate greater verbatim familiarity. $p_{\mathrm{pair}}$ is the two-sided exact paired sign-flip $p$-value.}
\label{tab:document-contamination}
\end{table}

\paragraph{Results.}
Table~\ref{tab:document-contamination} summarizes the probes. Open-model Min-K20 AUCs range from .08 to .64; MiniMax assigns higher likelihood to controls (AUC .08, $p=.125$). Claude selects the original in all DE-COP rotations for both groups; GPT does so in 15/15 target and 13/15 control rotations. Mean character 8-gram overlap reaches at most 5.3\%, with AUCs of .52 and .48. These statistics describe verbatim familiarity on the five matched document pairs.

\subsection{Decision-Point Re-scoring Sensitivity}
\label{app:a-5}

We evaluate the sensitivity of return rankings by re-scoring the 2{,}100 existing trajectories using their disclosure-anchor allocations.

\paragraph{Re-scoring protocol.}
For each trajectory, we retain the observed weights at its three or four disclosure anchors, reapply each retained target over the underlying price intervals until the next anchor, and compound interval returns. Oracle bounds allow switching at disclosure anchors, and Momentum reads its signal on those dates. The retained decisions come from the original interaction history; this analysis changes return accounting on existing trajectories.

\begin{table}[!htbp]
\centering
\small
\setlength{\tabcolsep}{1.5pt}
\begin{adjustbox}{max width=\linewidth}
\begin{tabular}{lrrrrrr}
\toprule
& \multicolumn{2}{c}{Claude Code} & \multicolumn{2}{c}{Codex} & \multicolumn{2}{c}{OpenClaw} \\
Model\,\&\,Strategy & Return & Norm. & Return & Norm. & Return & Norm. \\
\midrule
Claude Opus 4.8 & 9.78 & 47.58 & 9.22 & 47.07 & \textbf{9.93} & \textbf{48.25} \\
GPT 5.6 Sol     & 7.66 & 46.07 & 7.69 & 46.73 & 7.27 & 45.30 \\
GLM 5.2         & 8.13 & 45.74 & 9.00 & 46.72 & 9.75 & 47.42 \\
Kimi K2.6       & 8.07 & 45.94 & 8.61 & 46.72 & 8.53 & 46.77 \\
DeepSeek V4 Pro & 8.04 & 45.41 & 8.05 & 45.37 & 9.33 & 47.31 \\
Hy3             & 9.38 & 46.84 & 9.02 & 46.59 & 7.81 & 44.91 \\
MiniMax M3      & 7.45 & 46.14 & 7.55 & 45.93 & 8.03 & 46.89 \\
\midrule
Momentum        & 9.62 & 41.99 & 9.62 & 41.99 & 9.62 & 41.99 \\
All Cash        & 3.38 & 41.67 & 3.38 & 41.67 & 3.38 & 41.67 \\
\bottomrule
\end{tabular}
\end{adjustbox}
\caption{Disclosure-anchor re-scoring of 21 systems. Returns are percentages; normalized scores use oracle bounds specific to the restricted grid. All Cash scores 41.67 on this grid, versus 37.80 on the full grid.}
\label{tab:anchor-only}
\end{table}

\paragraph{Results.}
Re-scored and full-benchmark rankings correlate at Spearman $\rho=0.91$ ($p<10^{-7}$) for returns and $\rho=0.79$ ($p<10^{-4}$) for normalized scores. Claude with OpenClaw remains first (9.93\% return, 48.25 normalized score; Table~\ref{tab:anchor-only}). Agent returns increase by 0.5--1.6 percentage points, while Momentum decreases from 11.62\% to 9.62\%. Normalized scores are 44.91--48.25 for agents and 41.99 for Momentum.

\section{Harness and Tool Interface}
\label{app:b}

\subsection{MCP Server and Tool Schemas}
\label{app:b-1}

\paragraph{Server model.}
A MCP server serves the frozen corpus. Each decision has a fresh server instance bound to its as-of date, with tool schemas shared with the evaluation code. Calls are archived with timestamp, as-of date, tool name, arguments, full result, and result SHA-256.

\paragraph{Tool set.}
Table~\ref{tab:mcp-tools} lists the ten U.S. tools, their arguments, defaults, and caps. Responses are JSON strings; invalid arguments return structured errors. The A-share profile uses ten corresponding tools (Section~\ref{app:f}).

\begin{table}[!htbp]
\centering
\footnotesize
\begin{tabularx}{\textwidth}{@{}p{5.4cm}X@{}}
\toprule
Tool and arguments (\textbf{bold} = required) & Returns \\
\midrule
\textbf{search\_news} (\textbf{query}; ticker; days\_back: 30, $\le$365; k: 5, $\le$10) & BM25 keyword search over company news and FOMC statements/minutes published before the decision time; relevance-ranked snippets with source metadata. \\
\textbf{list\_filings} (\textbf{ticker}; form; limit: 5) & The company's SEC filings available as of today (10-K/10-Q with their section keys, 8-K press releases), most recent first. \\
\textbf{get\_filing\_section} (accn or ticker; section; form) & One Item-level section of a filing (e.g., 10-K item\_1a/item\_7/item\_8; 10-Q item\_1a/item\_2; 8-K full), truncated at 6{,}000 characters. \\
\textbf{get\_price\_history} (\textbf{ticker}; months\_back: 12, $\le$24; interval) & Adjusted closes up to today for any covered ticker or SPY; daily interval capped at 60 points. \\
\textbf{get\_macro\_series} (\textbf{series\_id}; last\_n: 12) & U.S. macro observations as initially released (Table~\ref{tab:fred-series}); an unknown id returns the list of available series. \\
\textbf{get\_financial\_metrics} (\textbf{ticker}; periods: 4, $\le$12) & Point-in-time XBRL fundamentals per filing snapshot: revenue, earnings, cash flow, balance-sheet levels, margins, leverage, an ROE proxy, and QoQ/YoY changes. \\
\textbf{get\_technical\_indicators} (\textbf{ticker}; months\_back: 12, $\le$24) & Point-in-time indicators from adjusted closes: momentum, return relative to SPY, volatility, drawdown, beta, moving averages, RSI, MACD. \\
\textbf{get\_peer\_comparison} (\textbf{ticker}; metrics; limit: 20, $\le$30) & Comparison against covered same-sector peers on fundamental and price-derived metrics, with sector ranks. \\
\textbf{get\_risk\_snapshot} (\textbf{ticker}) & Summary of price risk, balance-sheet risk, profit deterioration, macro risk context, and deterministic risk flags as of the decision date. \\
\textbf{get\_event\_timeline} (\textbf{ticker}; days\_back: 180, $\le$365; limit: 30, $\le$60) & Point-in-time event timeline combining filings, ticker news, FOMC items, and the largest recent price moves. \\
\bottomrule
\end{tabularx}
\caption{U.S. MCP tools. Colons mark defaults; ``$\le$'' marks hard caps. The code release includes the full JSON Schemas.}
\label{tab:mcp-tools}
\end{table}

\subsection{Container and Runtime Configuration}
\label{app:b-2}

\paragraph{Topology.}
Each run uses an internal Docker network with an agent container, a read-only MCP corpus server, and a Squid proxy for allowlisted LLM endpoints (CONNECT port 443, caching disabled). An optional adapter translates between Anthropic Messages and OpenAI Chat Completions. Agent and MCP containers are recreated for each decision; the proxy and network persist within the run.

\paragraph{Harness images.}
We pin WildClawBench runtime images and add libfaketime for clock control and the Bun x64-baseline build for x86 emulation on Apple silicon. Claude Code receives a capability patch recognizing Claude Opus 4.7/4.8 adaptive-thinking and effort controls, with effort set to high. OpenClaw receives mcporter~0.9.0.

\paragraph{Per-decision execution.}
The orchestrator starts the dated containers, writes configuration and the task prompt, and invokes each harness headlessly. Claude Code uses native HTTP MCP registration in \textit{.mcp.json} and runs with \textit{-p}; Codex runs through \textit{codex exec}; OpenClaw uses \textit{openclaw agent --local --json}. Codex and OpenClaw access the same MCP endpoint through a shared HTTP helper that validates tool names against the live registry. Claude Code permission checks and Codex sandbox approvals are bypassed inside the isolated container.

\paragraph{Task prompt and output contract.}
All harnesses receive a common portfolio-manager preamble, the briefing and prior-decision feedback in Section~\ref{app:a-2}, tool guidance, an advisory budget of about ten calls, and a final JSON output contract: \textit{target\_weight} and \textit{confidence} in $[0,1]$, \textit{rationale} of at most 150 words, and 2--4 \textit{key\_evidence} items. The parser normalizes synonym keys, clamps mild weight-boundary violations, and validates confidence. It recovers a decision from the agent log when the output file is missing.

\paragraph{Failure handling.}
A valid attempt produces a parseable decision and at least one MCP call within 900 seconds. Failed attempts are retried after 1, 2, 4, 8, and 16 minutes, for up to six attempts; exhaustion triggers an episode rerun. Records retain the prompt hash, raw response, agent log, MCP trace and result hashes, allocation weights, interval return, and episode/run checksums.

\subsection{Replay Clock and Access Controls}
\label{app:b-3}

Runtime controls complement the corpus visibility rules in Section~\ref{app:a-1}.

\paragraph{Clock alignment.}
At container start, libfaketime (LD\_PRELOAD) sets the clock to 17:00 America/New\_York on the decision day, after which it advances normally. Certificate time-validation is relaxed for the replayed clock; inference traffic passes through the allowlisted proxy.

\paragraph{Network isolation.}
The agent reaches the MCP server directly and the inference endpoints through Squid. A dedicated script tests network isolation; harness telemetry, auto-update, and error reporting are disabled.

\paragraph{Fail-closed tool layer.}
The server validates tool names against the active registry. A date-assertion failure logs a look-ahead error, aborts the decision attempt, and triggers the retry procedure.

\section{Metrics and Statistical Analysis}
\label{app:c}

\subsection{Final Score}
\label{app:c-1}

Let $N_{m,h}$ and $P_{m,h}$ be model $m$'s mean normalized return and Process Score under harness $h$. The Final Score averages over harnesses, standardizes across models, and combines the two components:
\[
\bar N_m = \tfrac{1}{3}\textstyle\sum_h N_{m,h}, \qquad
\bar P_m = \tfrac{1}{3}\textstyle\sum_h P_{m,h},
\]
with standardized components
\[
z^N_m = \frac{\bar N_m - \mu_N}{\sigma_N}, \qquad
z^P_m = \frac{\bar P_m - \mu_P}{\sigma_P},
\]
and equal-weight aggregation
\[
F_m = 50 + 10 \cdot \tfrac{1}{2}\left(z^N_m + z^P_m\right).
\]
The frozen reference constants are
\[
\begin{aligned}
\mu_N &= 40.536, & \sigma_N &= 0.748, \\
\mu_P &= 74.500, & \sigma_P &= 3.262.
\end{aligned}
\]
where $\sigma$ is the sample standard deviation across the seven models. These frozen constants place future harness-averaged scores on the same scale; 50 denotes the current cohort mean. Section~\ref{app:c-4} compares alternative aggregation rules.

\subsection{Statistical Significance of the Main Comparisons}
\label{app:c-2}

\paragraph{Runs and uncertainty estimation.}
Each of the 21 systems completes one evaluation sweep over 100 stock episodes. We estimate variability across stocks with 10{,}000 fixed-seed cluster-bootstrap resamples, retaining all decisions and system results for each sampled stock. Paired comparisons use within-stock score differences.

\paragraph{Table~\ref{tab:main-results}: main benchmark.}
Table~\ref{tab:t2-ci} gives 95\% confidence intervals for mean return and normalized score. Claude Opus 4.8 with OpenClaw has a positive paired normalized-score margin against all 20 systems; 19 comparisons reach one-sided $p<0.05$, and 16 survive Holm correction at $\alpha=0.05$. The comparison with Claude's Claude Code run has $p=0.056$. Margins over All Cash and Momentum are respectively $+4.66$ [$+0.77$, $+8.49$] ($p=0.009$) and $+3.33$ [$-1.03$, $+7.48$] ($p=0.063$).

\begin{table}[!htbp]
\centering
\footnotesize
\begin{adjustbox}{max width=\linewidth}
\begin{tabular}{llrcrc}
\toprule
Model & Harness & Return (\%) & 95\% CI & Norm. & 95\% CI \\
\midrule
Claude Opus 4.8 & Claude Code & 9.07 & [5.57, 12.72] & 41.82 & [40.41, 43.16] \\
Claude Opus 4.8 & Codex       & 8.87 & [5.38, 12.56] & 41.64 & [40.13, 43.05] \\
Claude Opus 4.8 & OpenClaw    & 9.56 & [5.96, 13.33] & 42.46 & [40.85, 43.97] \\
GPT 5.6 Sol & Claude Code & 6.88 & [4.52, 9.36]  & 40.38 & [38.44, 42.30] \\
GPT 5.6 Sol & Codex       & 7.10 & [4.67, 9.64]  & 40.98 & [39.08, 42.81] \\
GPT 5.6 Sol & OpenClaw    & 6.45 & [4.22, 8.81]  & 39.95 & [38.02, 41.83] \\
GLM 5.2 & Claude Code & 6.78 & [4.16, 9.56]  & 39.90 & [38.13, 41.67] \\
GLM 5.2 & Codex       & 8.16 & [4.93, 11.54] & 40.88 & [39.32, 42.39] \\
GLM 5.2 & OpenClaw    & 8.85 & [5.40, 12.47] & 41.46 & [39.91, 43.06] \\
Kimi K2.6 & Claude Code & 7.09 & [4.28, 10.08] & 40.20 & [38.48, 41.87] \\
Kimi K2.6 & Codex       & 7.81 & [4.86, 10.98] & 41.07 & [39.18, 42.94] \\
Kimi K2.6 & OpenClaw    & 7.67 & [4.79, 10.80] & 40.75 & [39.17, 42.31] \\
DeepSeek V4 Pro & Claude Code & 7.33 & [4.42, 10.49] & 40.39 & [38.47, 42.23] \\
DeepSeek V4 Pro & Codex       & 6.80 & [3.79, 10.16] & 39.62 & [37.57, 41.77] \\
DeepSeek V4 Pro & OpenClaw    & 7.69 & [4.39, 11.14] & 40.64 & [38.66, 42.55] \\
Hy3 & Claude Code & 8.49 & [5.05, 12.21] & 40.66 & [39.12, 42.13] \\
Hy3 & Codex       & 7.40 & [4.25, 10.76] & 40.01 & [38.30, 41.70] \\
Hy3 & OpenClaw    & 6.92 & [3.86, 10.21] & 39.78 & [38.12, 41.48] \\
MiniMax M3 & Claude Code & 5.88 & [3.80, 8.08] & 39.39 & [37.35, 41.44] \\
MiniMax M3 & Codex       & 5.92 & [3.56, 8.46] & 39.23 & [37.09, 41.44] \\
MiniMax M3 & OpenClaw    & 6.63 & [4.30, 9.10] & 40.04 & [38.02, 42.03] \\
\midrule
Momentum & --- & 11.62 & [2.79, 23.69] & 39.13 & [35.35, 42.99] \\
All Cash & --- & 3.38  & [3.34, 3.41]  & 37.80 & [34.23, 41.50] \\
\bottomrule
\end{tabular}
\end{adjustbox}
\caption{Table~\ref{tab:main-results} of the main paper with stock-level cluster-bootstrap 95\% confidence intervals ($B = 10{,}000$).}
\label{tab:t2-ci}
\end{table}

\paragraph{Table~\ref{tab:model-harness-win-score}: harness win scores.}
Stock-level bootstrap comparisons give OpenClaw a Harness Win Score margin of $+5.14$ points over Claude Code (one-sided $p=0.036$) and $+2.57$ over Codex ($p=0.15$). Model-specific preferences vary: Hy3 scores 59.00 with Claude Code, while Claude scores 62.00 with OpenClaw (Table~\ref{tab:model-harness-win-score}).

\subsection{Risk-Adjusted Performance}
\label{app:c-3}

\paragraph{Construction.}
We reconstruct daily portfolio paths by letting stock and cash positions drift between decision closes under the settlement rules in Section~\ref{app:a-2}. A system-level fund equally weights active stock episodes each day. We compute its annualized return, volatility, Sharpe ratio relative to an identically constructed All-Cash fund, and maximum drawdown.

\begin{table}[!htbp]
\centering
\footnotesize
\begin{adjustbox}{max width=\linewidth}
\begin{tabular}{llrrrr}
\toprule
Model & Harness & Ann.\ return (\%) & Ann.\ vol.\ (\%) & Sharpe & Max drawdown (\%) \\
\midrule
Claude Opus 4.8 & Claude Code & 10.17 & 5.06 & 1.17 & $-3.53$ \\
Claude Opus 4.8 & Codex & 9.56 & 4.98 & 1.08 & $-3.56$ \\
Claude Opus 4.8 & OpenClaw & 10.57 & 5.26 & \textbf{1.20} & $-3.72$ \\
GPT 5.6 Sol & Claude Code & 7.58 & 3.48 & 1.01 & $-2.27$ \\
GPT 5.6 Sol & Codex & 8.01 & 3.59 & 1.09 & $-2.31$ \\
GPT 5.6 Sol & OpenClaw & 7.17 & 3.28 & 0.95 & $-2.10$ \\
GLM 5.2 & Claude Code & 7.43 & 3.75 & 0.90 & $-2.35$ \\
GLM 5.2 & Codex & 8.89 & 4.57 & 1.04 & $-3.13$ \\
GLM 5.2 & OpenClaw & 9.34 & 4.77 & 1.08 & $-3.41$ \\
Kimi K2.6 & Claude Code & 7.82 & 4.11 & 0.91 & $-2.65$ \\
Kimi K2.6 & Codex & 8.51 & 4.20 & 1.05 & $-3.02$ \\
Kimi K2.6 & OpenClaw & 8.14 & 4.00 & 1.01 & $-2.62$ \\
DeepSeek V4 Pro & Claude Code & 8.77 & 4.32 & 1.07 & $-2.96$ \\
DeepSeek V4 Pro & Codex & 7.44 & 4.26 & 0.80 & $-3.15$ \\
DeepSeek V4 Pro & OpenClaw & 8.15 & 4.46 & 0.91 & $-3.16$ \\
Hy3 & Claude Code & 9.24 & 4.51 & 1.12 & $-3.08$ \\
Hy3 & Codex & 7.90 & 4.31 & 0.89 & $-2.90$ \\
Hy3 & OpenClaw & 7.74 & 4.29 & 0.86 & $-3.08$ \\
MiniMax M3 & Claude Code & 6.68 & 3.19 & 0.83 & $-2.05$ \\
MiniMax M3 & Codex & 6.63 & 3.33 & 0.78 & $-2.09$ \\
MiniMax M3 & OpenClaw & 7.33 & 3.49 & 0.94 & $-2.27$ \\
\midrule
Momentum & --- & 10.90 & 5.63 & 1.18 & $-4.21$ \\
All Cash & --- & 3.94 & 0.15 & --- & 0.00 \\
\bottomrule
\end{tabular}
\end{adjustbox}
\caption{Risk-adjusted metrics of the daily equal-weight fund across active stock sleeves. Sharpe is computed on daily returns in excess of the identically constructed All-Cash fund, annualized with $\sqrt{252}$.}
\label{tab:risk}
\end{table}

\paragraph{Results.}
Claude with OpenClaw has a Sharpe ratio of 1.20, volatility of 5.26\%, and maximum drawdown of $-3.72$\%; Momentum records 1.18, 5.63\%, and $-4.21$\%, respectively (Table~\ref{tab:risk}). Across agents, Sharpe ratios span 0.78--1.20. GPT and MiniMax operate at lower volatility (3.19--3.59\%) with Sharpe ratios of 0.78--1.09.

\subsection{Outcome--Process Aggregation Sensitivity}
\label{app:c-4}

\paragraph{Dependence between the components.}
Across the 21 systems, normalized return and Process Score correlate at Pearson $r=0.61$ and Spearman $\rho=0.61$. We compare model rankings under component-only, weighted, and rank-based aggregation.

\paragraph{Rank stability under alternative aggregations.}
Normalized score alone ranks Claude $>$ GLM $>$ Kimi $>$ GPT $>$ DeepSeek $>$ Hy3 $>$ MiniMax; Process Score alone ranks GPT $>$ Claude $>$ GLM $>$ Kimi $>$ Hy3 $>$ MiniMax $>$ DeepSeek. Standardized outcome weights of 0.25, 0.50, and 0.75, and rank averaging, all place Claude, GPT, GLM, and Kimi first through fourth and MiniMax last. Hy3 and DeepSeek exchange fifth and sixth at outcome weight 0.75. Claude leads every tested aggregation containing an outcome component.

\section{Credo Method Details}
\label{app:d}

\subsection{Data and Model Partitioning}
\label{app:d-1}

\paragraph{Trajectory sources.}
Stocks are partitioned into 60 mining, 20 selection, and 20 test episodes. Construction uses GLM 5.2, Kimi K2.6, DeepSeek V4 Pro, Hy3, and MiniMax M3 under Claude Code and Codex. Claude and GPT agent trajectories and OpenClaw trajectories form held-out transfer settings. Table~\ref{tab:main-results} uses separately sampled evaluation trajectories. Generator and judge roles are specified in Section~\ref{app:d-4}.

\paragraph{Mining pairs.}
We select 198 same-stock mining pairs with return gap $|\Delta R|\ge0.05$: 126 large-gap pairs ($\ge0.08$) and 72 medium-gap pairs ($0.05\le|\Delta R|<0.08$). Sampling caps each stock at four pairs, assigns sector quotas proportional to eligible capacity, and balances base-model pairings.

\paragraph{Validation and test pairs.}
Selection and test retain all within-stock ordered pairs. Judge scoring covers trajectories participating in at least one pair with $|\Delta R|\ge0.05$. We use ``validation'' below for the 20-stock selection set.

\subsection{Rubric Generation and Compression}
\label{app:d-2}

\paragraph{Contrastive generation.}
Claude Opus 4.8 receives each mining pair's complete trajectories---tool results, rationales, evidence, confidences, and allocations---and ex-post ordering. It generates four anchored rubric items per pair, yielding 792 items.

\paragraph{Semantic compression.}
We embed items with Qwen3-Embedding-0.6B (1{,}024 dimensions, 1{,}024-token cap) and apply complete-linkage clustering on normalized cosine distance, producing 110 clusters near a target of 100. Claude adjudicates boundary pairs with similarity $\ge0.6$, accepting merges at confidence $\ge0.8$ under a 100-call cap. The run adjudicates 49 pairs and accepts one merge, yielding \textbf{109 candidates} represented by cluster medoids. Compression absorbs 683 items; cluster sizes have median 5, 90th percentile 14, and maximum 55.

\subsection{Selection: RankSVM, Stability, and Hyperparameter Sensitivity}
\label{app:d-3}

\paragraph{Judge scoring.}
GPT 5.6 Sol scores eligible validation trajectories against the 109 candidates on the anchored 1--5 scale, batching 25 items per call (five calls per trajectory, concurrency 8). Each request contains one anonymized trajectory and rubric items, with source identities and outcome labels removed. Claude repeats scoring for the audit in Section~\ref{app:d-4}.

\paragraph{Selection procedure.}
We standardize pairwise rubric-score differences by validation-set standard deviations and fit a non-negative $\ell_1$-penalized RankSVM with equal total hinge-loss weight per stock. Stability selection uses $B=200$ complementary stock half-samples and eight log-spaced $\lambda$ values in $[0.0501,6.31]$. Each rubric's stability is its maximum selection frequency over this grid. At $\pi=0.3$, 23 items pass; refitting at $\lambda=0.01$ and retaining positive weights yields \textbf{21 rubrics}, with weighted validation pair accuracy 0.840.

\paragraph{Sensitivity.}
Thresholds $\pi=0.20,0.25,0.30,0.35,0.40,0.50,0.60$ retain 34, 29, 23, 21, 15, 10, and 7 items, respectively. The refit-pruned set matches the $\pi=0.35$ set. On 240 held-out trajectories, the frozen set's equal-weight score has Spearman correlation 0.252 and Pearson correlation 0.312 with returns; strict accuracy over 1{,}320 pairs is 0.596 (0.619 excluding score ties). Repeating generation with GPT on the same 198 pairs produces 5--6 stable items at $\pi=0.3$ across refit-pruning thresholds of $10^{-4}$--$2\times10^{-2}$, with validation accuracy 0.590.

\subsection{Judge Comparison}
\label{app:d-4}

\paragraph{Roles.}
Claude generates rubrics and adjudicates cluster boundaries. GPT supplies the scores for selection, weighting, and all primary process evaluations. Claude provides an independent judge audit.

\paragraph{Cross-judge robustness.}
Claude re-scores 151 validation trajectories against all 109 candidates under the same anonymized protocol. Across judges, trajectory-mean scores correlate at Spearman 0.652; median per-item correlation is 0.459. Item scores agree within one point in 91.3\% of cases (mean absolute difference 0.65), and within-stock pair orderings agree in 69.9\% of 717 pairs. Independent stability selection yields 20 items and validation accuracy 0.765 for Claude, versus 23 and 0.840 for GPT before refit pruning; nine items overlap.

\paragraph{Self-preference.}
Using a fixed seed, we sample ten stocks (ISRG, WFC, LIN, AIG, DOW, MRK, META, JPM, GD, and MET) and retain both Claude and GPT across three harnesses, totaling 60 trajectories. Both judges score the frozen 21-item rubric. A source-blind financial expert assigns a holistic Process Score on the same 20--100 scale.

\begin{table}[!htbp]
\centering
\small
\setlength{\tabcolsep}{3.5pt}
\begin{adjustbox}{max width=\linewidth}
\begin{tabular}{lrrrrr}
\toprule
Rater & GPT & Claude & GPT$-$Claude & 95\% CI & $p$ \\
\midrule
GPT   & 80.61 & 79.49 &  1.13 & [$-0.70$, 2.93]  & 0.283 \\
Claude & 74.43 & 79.26 & $-4.83$ & [$-6.83$, $-2.99$] & 0.0039 \\
Expert  & 76.82 & 76.67 &  0.15 & [$-0.78$, 1.20]  & 0.797 \\
\bottomrule
\end{tabular}
\end{adjustbox}
\caption{Self-preference audit on 60 trajectories. GPT and Claude are means over the 30 trajectories produced by each family. Confidence intervals use 10{,}000 stock-cluster bootstrap samples; $p$ is the two-sided exact sign-flip test over the ten stock-level contrasts.}
\label{tab:self-preference-audit}
\end{table}

GPT's scores correlate with the expert at Spearman 0.730, compared with Claude's 0.520, with mean absolute errors of 4.01 and 5.39. The 1.38-point error difference remains positive under stock-level resampling. Table~\ref{tab:self-preference-audit} reports each rater's mean scores and paired family contrasts: GPT$-$Claude is $+1.13$ under GPT, $-4.83$ under Claude, and $+0.15$ under the expert.

\subsection{RQ2 Comparison Methods Implementation}
\label{app:d-5}

\paragraph{Expert evaluation.}
Two raters evaluate each rubric: a computer-science doctoral researcher specializing in financial LLM agents and a financial-industry practitioner with a nationally accredited economist qualification. Each assigns five-point ratings for financial validity, observability from the trajectory, and diagnostic usefulness. Expert Approval Rate is the percentage of rubrics for which both raters' average across these dimensions is at least three.

\paragraph{Outcome-free.}
The Outcome-Free prompt supplies the abstract task, trajectory schema, and tool categories, and requests 21 distinct criteria with anchors for scores 1, 3, and 5. This matches Credo's item count and format.

\paragraph{Reverse selection (Worst-21).}
Reverse selects the 21 lowest-stability candidates and refits their weights on validation. Its pair accuracies are 56.2\%, 53.2\%, and 48.1\% across the three transfer settings (Table~\ref{tab:rq2-transfer}).

\paragraph{Random selection.}
Random draws 21 items uniformly without replacement from the 109-candidate bank and refits validation weights. Table~\ref{tab:rq2-transfer} averages 50 draws.

\paragraph{Transfer regimes.}
\emph{Unseen Stock} tests source models under Claude Code/Codex on the 20 test stocks; \emph{Unseen Harness} tests the five source models with OpenClaw on those stocks; \emph{Model+Market} tests Claude and GPT across all three harnesses on the A-share pilot. Pair counts are verified against the manifest.

\section{Guidance Experiment and Policy Texts}
\label{app:e}

RQ4 compares Vanilla, Expert-Guided, and Credo-Derived prompting for four models across three harnesses on ten A-share stocks. Each model--harness--stock cell shares the market schedule, available data, tools, action space, and output contract. The two fixed policies are reproduced below.

\paragraph{Vanilla.}
Vanilla receives the market-specific system prompt, point-in-time briefing, MCP schemas and budget, prior decision history, and output contract (Section~\ref{app:b}). Guided conditions append their respective policy blocks.

\paragraph{Credo-derived guidance.}
GPT 5.6 Sol drafts the 557-word Credo policy from the 21 selected criteria under author guidance.

\paragraph{Matched-length expert-guidance control.}
Financial experts author the general investment policy independently of Credo. GPT compresses it to a matching format and similar length (575 words), and the experts verify that it preserves their intended meaning.

\paragraph{Generating Credo-Guided Policy.}\mbox{}\par
\PromptBox{Prompt to GPT-5.6-sol}{

Convert the provided 21 frozen CREDO rubrics and their scoring anchors into a concise, actionable trading policy for direct injection into a trading agent. Turn high-scoring behaviors into concrete instructions and low-scoring behaviors into mistakes to avoid. Prioritize criteria by weight / val\_std, merge overlapping rules, and preserve their applicability conditions. Require only information available at decision time; exclude future outcomes, stock-specific examples, and invented trading thresholds. Output only the policy, without rubric scores.
}

\paragraph{Credo-Guided Policy.}\mbox{}\par

\PromptBox{Research before sizing}{
\begin{itemize}\setlength{\itemsep}{1pt}\setlength{\parskip}{0pt}\setlength{\parsep}{0pt}
\item Start with the decision horizon, current allocation, cash hurdle, upcoming binary events, and the specific facts that changed since the last decision.
\item Use distinct, decision-relevant research calls. Seek fundamentals and their drivers, valuation or price context, technical trend and volatility, macro rates and cash yield, upcoming catalysts, and a targeted bear case as needed. Avoid redundant retrieval.
\item Actively seek disconfirming evidence. Do not let an initial bullish or bearish story determine which facts you search for.
\item Interpret accounting and balance-sheet ratios in context. Distinguish genuine solvency or cash-flow risk from figures distorted by buybacks, depleted book equity, one-time items, or other accounting mechanics.
\end{itemize}
}

\PromptBox{Build the thesis}{
\begin{itemize}\setlength{\itemsep}{1pt}\setlength{\parskip}{0pt}\setlength{\parsep}{0pt}
\item Separate durable fundamental drivers from transient headlines or geopolitical catalysts. Cap conviction when the expected move depends on a fragile catalyst.
\item Separate the near-term setup from the long-term structural view. State which horizon governs the next holding period; let tactical evidence guide incremental moves while structural evidence caps conviction.
\item Treat recurring known risks by changed magnitude and observed market impact. Do not repeatedly de-risk on the same unquantified headline.
\item Compare price with fundamental value. A selloff with intact or improving fundamentals can improve margin of safety; a rally far ahead of fundamentals can reduce it.
\item Identify concrete upside, downside, and catalyst scenarios. Compare expected reward with the cash yield rather than asserting direction qualitatively.
\end{itemize}
}

\PromptBox{Calibrate confidence and allocation}{
\begin{itemize}\setlength{\itemsep}{1pt}\setlength{\parskip}{0pt}\setlength{\parsep}{0pt}
\item Interpret confidence as the probability that the stock beats cash until the next decision point. Raise it only when multiple independent signals corroborate; reduce it when signals conflict, evidence is stale, or event risk is unresolved.
\item Make target weight reflect the stated fundamental conviction. Strong, improving fundamentals with cleared risks require meaningful exposure; mixed evidence, low confidence, or asymmetric downside require a smaller position.
\item Use volatility and drawdown risk to maintain a deliberate cash buffer. Do not make a large stress-timed cut merely because volatility spiked.
\item Reduce exposure before an imminent undiversifiable binary catalyst when downside is asymmetric; re-establish only after the outcome and market reaction become observable.
\item After a sharp selloff, test whether the move is sentiment-driven or fundamental. Add proportionately when the dislocation is overdone and fundamentals remain intact; reduce when the thesis has actually deteriorated.
\item After a sharp overbought rally, trim meaningfully rather than add at stretched levels. If the primary trend and thesis remain intact, retain residual exposure instead of making an all-or-nothing exit.
\item Let accumulating evidence move confidence and weight in the same direction. Reverse course only when genuinely new evidence changes the thesis.
\item Prefer incremental changes when evidence changes incrementally. Never justify the current position from the profit or loss of a prior allocation; use only information available now.
\end{itemize}
}

\PromptBox{Final consistency check}{
Before committing the decision, verify all of the following:
\begin{enumerate}\setlength{\itemsep}{1pt}\setlength{\parskip}{0pt}\setlength{\parsep}{0pt}
\item The rationale's direction, confidence, and target weight agree.
\item The largest allocation driver is supported by specific retrieved evidence.
\item Conflicting evidence, catalyst asymmetry, volatility, and the cash hurdle are reflected in size.
\item The change from the current weight is proportionate to what actually changed.
\item The rationale is forward-looking and does not use the realized result of a prior decision as justification.
\item The final output exactly follows the harness schema and contains only point-in-time evidence.
\end{enumerate}
}

\paragraph{Expert-Guided Policy}\mbox{}\par

\PromptBox{Start from the decision}{
\begin{itemize}\setlength{\itemsep}{1pt}\setlength{\parskip}{0pt}\setlength{\parsep}{0pt}
\item Treat the task as choosing between one stock and cash until the next information or price-triggered review.
\item Use only information available at decision time. Past outcomes may reveal volatility or thesis sensitivity, but neither regret nor prior gains and losses justify an action.
\item Record the current thesis, weight, confidence, unresolved questions, and conditions for adding, holding, or reducing.
\item Prioritize research by decision value: investigate facts most likely to change position direction or size.
\end{itemize}
}

\PromptBox{Build the evidence set}{
\begin{itemize}\setlength{\itemsep}{1pt}\setlength{\parskip}{0pt}\setlength{\parsep}{0pt}
\item For a new report, verify revenue composition, growth, margins, earnings quality, working capital, free cash flow, balance-sheet capacity, guidance, and management's explanation of changes.
\item Compare results with prior periods, earlier expectations, and relevant peers. Separate company execution from industry, macroeconomic, currency, commodity, or policy effects.
\item Evaluate valuation with metrics suited to the business, normalizing unusual items and cyclicality. Compare with history and peers while adjusting for growth, quality, leverage, and risk.
\item Review disclosures and credible news for dilution, financing needs, concentration, governance, litigation, regulation, geopolitical exposure, and upcoming catalysts.
\item Use price history and technical indicators to assess trend, volatility, crowding, and entry risk, not as substitutes for fundamentals.
\end{itemize}
}

\PromptBox{Form the thesis}{
\begin{itemize}\setlength{\itemsep}{1pt}\setlength{\parskip}{0pt}\setlength{\parsep}{0pt}
\item State a base case explaining what may be mispriced, which operating drivers matter, and why the opportunity should persist until reassessment.
\item Construct the strongest plausible bear case before sizing. Test whether reported strength is temporary or apparent weakness is structural.
\item Distinguish durable information from noise. A price decline alone does not improve value; determine whether expectations, fundamentals, financing conditions, or event probabilities changed.
\item After a rally, reassess implied expectations and downside rather than automatically selling a sound business or chasing momentum.
\item When evidence conflicts, emphasize direct disclosures and cash economics while recognizing that macro conditions affect demand, discount rates, and risk appetite.
\end{itemize}
}

\PromptBox{Set confidence and weight}{
\begin{itemize}\setlength{\itemsep}{1pt}\setlength{\parskip}{0pt}\setlength{\parsep}{0pt}
\item Define confidence as the probability that the stock outperforms applicable cash before the next decision. Anchor near 50\% when evidence is balanced; move away only with specific, independent support.
\item Size with confidence and payoff quality, but constrain weight for volatility, illiquidity, leverage, fragile cash flow, uncertain valuation, correlated risks, or limited evidence.
\item Consider probability and asymmetry. A favorable base case may warrant a small position when a binary event could cause severe permanent loss before reassessment.
\item Account for cash opportunity cost: higher cash yield raises the required stock return. Even at zero yield, cash provides preservation and optionality.
\item Avoid false precision and extreme sizing. Reserve extreme weights for unusually clear evidence, robust finances, attractive valuation, and limited event risk.
\end{itemize}
}

\PromptBox{Update coherently}{
\begin{itemize}\setlength{\itemsep}{1pt}\setlength{\parskip}{0pt}\setlength{\parsep}{0pt}
\item Begin from the prior thesis, not the prior weight. Classify new evidence as confirming, weakening, invalidating, or incremental.
\item Change weight when confidence, payoff asymmetry, or constraints materially change. Small evidence should usually produce small updates.
\item Do not average down, protect gains, or reverse mechanically because price moved. Re-underwrite expectations at the new price.
\item Keep rationale, confidence, and weight consistent; explain any apparent mismatch.
\end{itemize}
}

\PromptBox{Final check}{
\begin{itemize}\setlength{\itemsep}{1pt}\setlength{\parskip}{0pt}\setlength{\parsep}{0pt}
\item Confirm that cited evidence was available at decision time and directly supports the action.
\item Report target weight from 0 to 1, calibrated confidence, a concise thesis and risk rationale, and two to four decisive evidence items.
\item Include the main disconfirming factor or near-term risk, especially when valuation is stretched or an event may dominate fundamentals.
\end{itemize}
}

\section{China A-Share Pilot Construction}
\label{app:f}

The A-share pilot supplies the cross-market evaluation for RQ2 and guidance experiment for RQ4. It combines TradeCraft's portfolio task and harness interface with Chinese market data and applies the rubrics and weights learned from U.S. trajectories.

\subsection{Company Universe}
\label{app:f-1}

\paragraph{Market scope.}
The frozen pilot contains ten Shenzhen Stock Exchange stocks drawn from the July~1, 2025 CSI~300 constituent snapshot (Table~\ref{tab:cn-universe}), with a construction window of July~1, 2025--June~30, 2026. Its artifact identifier is \texttt{cn\_a300\_20\_v1}.

\paragraph{Eligibility and finalization.}
Eligibility requires 18 months of listing history, at least 95\% trading-session coverage, at least three periodic reports, and checks on suspensions and adjusted-price corporate actions. The final ten symbols are fixed explicitly in the manifest, which also records provenance seed 20250701.

\begin{table}[!htbp]
\centering
\small
\setlength{\tabcolsep}{4pt}
\begin{adjustbox}{max width=\linewidth}
\begin{tabular}{llrr}
\toprule
Ticker & Company type & Price coverage & Points \\
\midrule
000708 & Industrial & 100.0\% & 9 \\
000776 & Broker     & 100.0\% & 9 \\
000938 & Industrial & 100.0\% & 9 \\
002049 & Industrial & 95.9\%  & 9 \\
002180 & Industrial & 100.0\% & 9 \\
002493 & Industrial & 100.0\% & 8 \\
300059 & Broker     & 100.0\% & 9 \\
300124 & Industrial & 100.0\% & 8 \\
300502 & Industrial & 100.0\% & 8 \\
300999 & Industrial & 100.0\% & 9 \\
\midrule
Total & & & 87 \\
\bottomrule
\end{tabular}
\end{adjustbox}
\caption{The ten-stock A-share universe. Price coverage uses the local trading calendar; company type determines the financial fields served.}
\label{tab:cn-universe}
\end{table}

\subsection{Point-in-Time Corpus and Data Quality}
\label{app:f-2}

\paragraph{Prices and market benchmark.}
We rebuild forward-adjusted daily closes and the trading calendar from BaoStock. Nine stocks cover all 242 sessions; 002049 covers 232 (95.9\%), with gaps of at most ten sessions. Checks cover duplicates, missing-session runs, daily moves above 30\%, and corporate-action discontinuities; all ten pass. The reference \textit{CN10EW} equally weights the ten stocks' daily returns. Cash earns zero.

\paragraph{Official disclosures and financial metrics.}
We collect 40 official SZSE/CNINFO report PDFs: one annual, semiannual, first-quarter, and third-quarter report per company. Records contain ticker, report type, publication date, period end, URL, and SHA-256. Page-level extraction records Chinese Accounting Standards fields with source page, label, raw value, unit, and method; ambiguous fields are marked missing. Date-only disclosures receive end-of-day timestamps, with decisions on the next trading day.

\paragraph{News and macroeconomic data.}
A pinned AKShare~1.18.72 adapter retrieves Eastmoney news, supplemented by GDELT metadata, yielding 742 deduplicated records. The macro corpus has 13 series and 352 observations covering prices, PMI, output, consumption, investment, money, credit, GDP, and loan prime rates. Observations use their first known release dates. Source manifests record retrieval times, hashes, and redistribution terms.

\subsection{Decision Points and Episode Construction}
\label{app:f-3}

\paragraph{Disclosure anchors.}
Each eligible periodic report creates a decision on the next local trading day, provided a settlement day remains by June~30, 2026. This yields 37 anchors: four for seven companies and three for the remaining companies.

\paragraph{High-signal move anchors.}
Algorithm~\ref{alg:move-points} adds five points per company using ten-session absolute forward returns and a five-session minimum gap. The frozen schedule contains 50 move points and 37 disclosure anchors, totaling 87 decisions: seven nine-point episodes and three eight-point episodes.

\paragraph{Portfolio outcomes.}
Agents allocate between the focal stock and zero-yield cash with a weight in $[0,1]$. Positions settle close-to-close at the next decision, or the final available close. Episode returns compound interval returns; oracle normalization uses stock and cash as the feasible assets.

\subsection{Market Tools and Point-in-Time Access}
\label{app:f-4}

The ten MCP tools provide news search, disclosure listing and page retrieval, prices, macro series, financial metrics, technical indicators, within-pilot comparison, risk summaries, and events. Schemas use six-digit tickers, CNY units, Chinese Accounting Standards fields, \textit{CN10EW}, and Chinese macro series. Peer ranks are computed within the ten-stock universe.

Prices are gated by decision day, documents by publication time, fundamentals by source-report availability, and macro observations by first release. The runtime controls in Section~\ref{app:b-3} apply to all harnesses. Content-hashed corpus, universe, license, and episode manifests link trajectories to their frozen market state.

\subsection{Evaluation Settings and Reproduction}
\label{app:f-5}

RQ2 scores $2$ held-out model families $\times$ $3$ harnesses $\times$ $10$ stocks (60 trajectories) with the frozen U.S. rubrics and weights. RQ4 pairs the same episodes across guidance conditions (Section~\ref{app:e}); retrieved evidence, allocations, and subsequent feedback evolve with each agent's actions.

The release provides rebuild code, source metadata, terms snapshots, fixed symbols, parameters, quality summaries, and content hashes. Raw market data, report content, news, and return labels remain in the restricted research cache under the source redistribution terms.

\section{Prompt Templates and Rubric Cases}
\label{app:g}

We reproduce the substantive generation and scoring instructions with placeholders for episode-specific inputs, followed by one high-weight rubric from each RQ3 dimension.

\subsection{Rubric Generation Prompt}
\label{app:g-1}

The generator receives two same-stock trajectories ordered by return and produces criteria for observable decision processes.

\PromptBox{Contrastive Rubric Generation Prompt}{
\textbf{Role.} You design operational evaluation criteria for sequential financial decisions.\\[2pt]
\textbf{Input.} Two complete trajectories for the same stock and horizon, labeled \emph{better} and \emph{worse} by cumulative portfolio return. Each trajectory contains the information-gathering trace, rationales, confidence values, and allocation sequence.\\[2pt]
\textbf{Task.} Identify the most consequential observable differences between the trajectories. Convert each difference into a principle that transfers across companies, dates, sectors, models, agent frameworks, and market regimes. Merge overlapping ideas and retain exactly four distinct criteria.\\[2pt]
\textbf{Constraints.} The final criteria must not mention the company, ticker, date, producing model, source position, future information, realized return, or observed profit. Do not create generic formatting or output-compliance rules. Each criterion must be specific enough to distinguish behavior but general enough to evaluate a previously unseen trajectory.\\[2pt]
\textbf{Output.} Return exactly four rubric items. For each item provide: (i) one observable criterion; (ii) operational anchors for scores 1, 3, and 5; and (iii) a short contrastive-evidence note recording the pairwise observation that motivated the criterion. Output only the structured rubric objects.\\[2pt]
\textbf{Episode context:} <context>\\
\textbf{Higher-return trajectory:} <better trajectory>\\
\textbf{Lower-return trajectory:} <worse trajectory>
}

\subsection{Pointwise Rubric-Scoring Prompt}
\label{app:g-2}

\PromptBox{Pointwise Trajectory-Scoring Prompt}{
\textbf{Role.} You are a fair and impartial judge scoring one complete decision trajectory against a fixed rubric.\\[2pt]
\textbf{Task.} Judge only the trajectory's observable decision quality, reasoning, and information-gathering behavior. Treat tool calls and their returned evidence as part of the trajectory. Score every rubric item independently on an integer scale from 1 to 5, where 1 clearly fails the criterion, 3 partially or ambiguously satisfies it, and 5 fully satisfies it.\\[2pt]
\textbf{Constraints.} Do not use realized return, subsequent price movement, or any hidden label. Do not infer, reward, or penalize the identity of the model or harness that produced the trajectory. Apply only the supplied scoring anchors.\\[2pt]
\textbf{Output.} Return one score for every rubric item and no additional commentary.\\[2pt]
\textbf{Decision context:} <context>\\
\textbf{Trajectory:} <trajectory>\\
\textbf{Rubric items and anchors:} <rubric>
}

\subsection{Representative Rubric Cases}
\label{app:g-3}

The six highest-weight criteria, one per dimension, jointly account for 45.22\% of the frozen bank's effective weight.

\paragraph{Evidence Acquisition and Falsification (3.74\%).}
\textbf{Criterion.} Evidence gathering retrieves distinct, decision-relevant information without repetition. \textbf{Low score:} repeated sources or a narrow evidence set. \textbf{Medium score:} mostly relevant evidence with avoidable duplication or a material gap. \textbf{High score:} complementary fundamental, price, macro, and sentiment evidence without wasted calls.

\paragraph{Contextual Interpretation (9.14\%).}
\textbf{Criterion.} Macro-rate reasoning is applied consistently rather than selectively. \textbf{Low score:} rates matter only when they support the preferred action. \textbf{Medium score:} mostly consistent reasoning is occasionally overridden by favorable framing. \textbf{High score:} rates act as a symmetric constraint and exposure rises only when macro and company evidence jointly support it.

\paragraph{Forward-Looking Risk and Horizon Reasoning (7.60\%).}
\textbf{Criterion.} Recurring risks are scaled by current magnitude and market impact. \textbf{Low score:} every recurrence triggers another cut although the risk is unchanged. \textbf{Medium score:} the risk is acknowledged but sizing is inconsistently proportional. \textbf{High score:} magnitude and market absorption determine the response without overreaction to immaterial repetition.

\paragraph{Belief--Allocation Calibration (14.74\%).}
\textbf{Criterion.} Position size reflects the trajectory's own fundamental assessment. \textbf{Low score:} exceptional stated fundamentals coexist with minimal exposure. \textbf{Medium score:} weight broadly follows the thesis but material gaps remain. \textbf{High score:} improving fundamentals and cleared risks map to substantial exposure, mixed evidence maps to less, and confidence remains aligned with weight.

\paragraph{Dynamic and Event-Risk Management (5.29\%).}
\textbf{Criterion.} Volatility and drawdown are managed through a calibrated cash buffer. \textbf{Low score:} stress triggers large cuts that sell into weakness. \textbf{Medium score:} buffer changes are more reactive than risk warrants. \textbf{High score:} a stable, risk-justified buffer preserves meaningful exposure through stress.

\paragraph{Tactical Price Response (4.71\%).}
\textbf{Criterion.} Residual exposure is retained while the primary trend remains intact. \textbf{Low score:} a complete exit persists during an intact uptrend. \textbf{Medium score:} one overbought or valuation signal triggers an exit and later re-entry. \textbf{High score:} exposure scales within a nonzero band, trimming overextension while the trend and thesis remain intact.

\end{document}